\documentclass[10pt,twocolumn,letterpaper]{article}
\usepackage[pagenumbers]{cvpr}
\newcommand{\archname}{VHA}
\newcommand{\selectname}{DLS} \newcommand{\selectfullname}{Discrete Layer Selection}
\newcommand{\vdabaseline}{VDN}
\newcommand{\fgdnbaseline}{FrameGDN}
\newcommand{\hhbaseline}{LinVideo}

\usepackage{array,tabularx}
\usepackage{colortbl}
\definecolor{TableAccent}{HTML}{368345}
\definecolor{TableHeader}{HTML}{EDF3E9}
\definecolor{TableGroup}{HTML}{F1F3EF}
\definecolor{TableOurs}{HTML}{F3F7F0}
\definecolor{TableBest}{HTML}{CFE3C5}
\definecolor{TableSecond}{HTML}{E3EEDC}
\newcommand{\tblbest}[1]{\cellcolor{TableBest}\textbf{#1}}
\newcommand{\tblsecond}[1]{\cellcolor{TableSecond}#1}
\newcommand{\tblhead}[1]{\textbf{#1}}
\newcommand{\tblours}{\rowcolor{TableOurs}}

\usepackage{iftex}
\ifPDFTeX\else
  \usepackage{fontspec}
\fi
\definecolor{cvprblue}{rgb}{0.21,0.49,0.74}
\usepackage[pagebackref,breaklinks,colorlinks,allcolors=cvprblue]{hyperref}

\definecolor{tealblue}{RGB}{16, 102, 102}
\definecolor{tealblueLight}{RGB}{232, 245, 244}
\definecolor{brightteal}{RGB}{45, 170, 165}
\definecolor{headerbg}{RGB}{240, 242, 245}
\definecolor{goodgreen}{RGB}{40, 140, 60}
\definecolor{badred}{RGB}{200, 50, 50}
\definecolor{principlebg}{RGB}{248, 249, 250}
\definecolor{ourrowbg}{RGB}{237,247,238}

\hypersetup{
  colorlinks=true,
  linkcolor=tealblue,
  citecolor=brightteal,
  urlcolor=brightteal
}

\usepackage{fontawesome5}
\newcommand{\hkust}{\raisebox{-0.15em}{\includegraphics[height=1.1em]{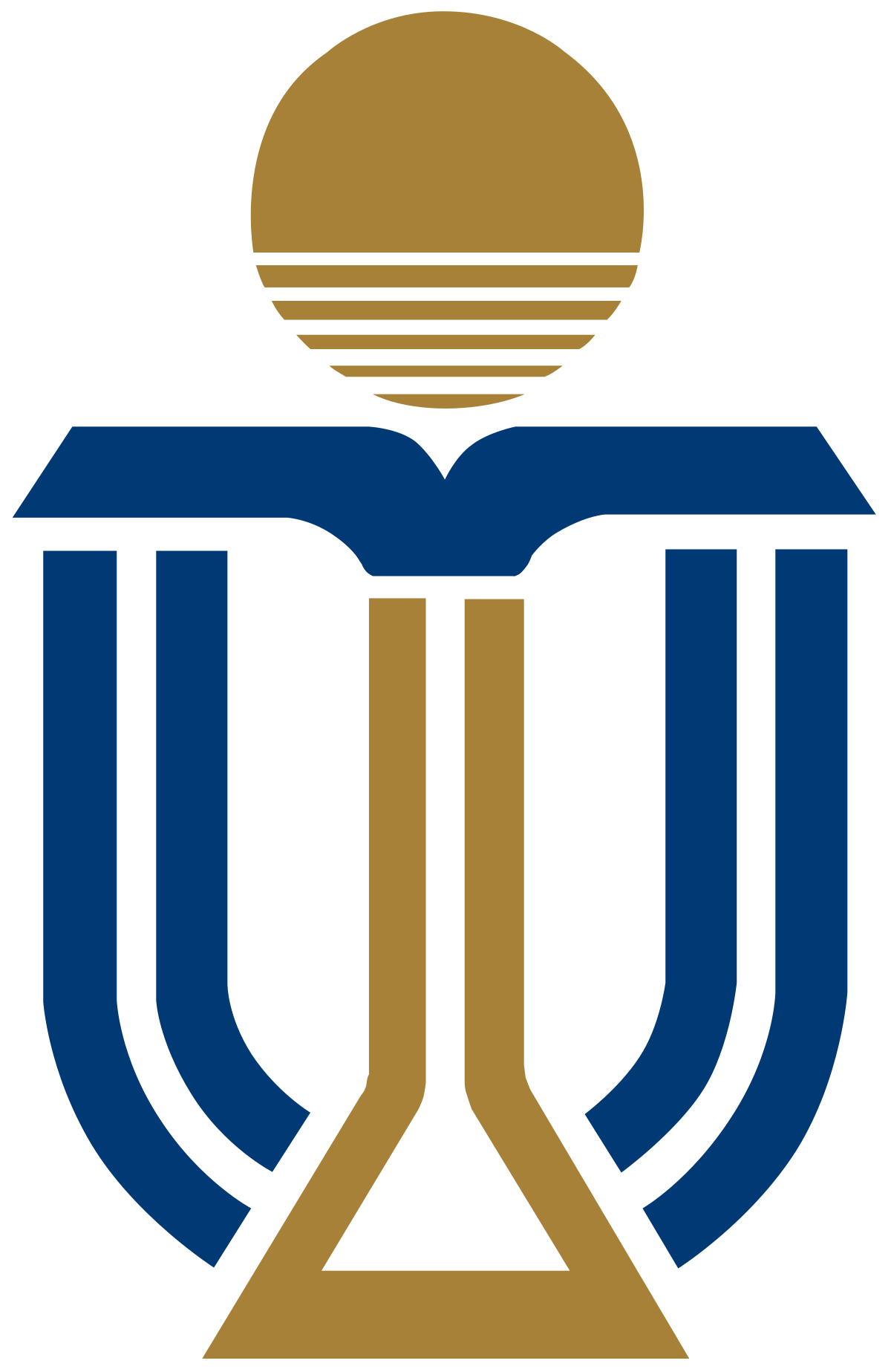}}}
\newcommand{\fdu}{\raisebox{-0.15em}{\includegraphics[height=1em]{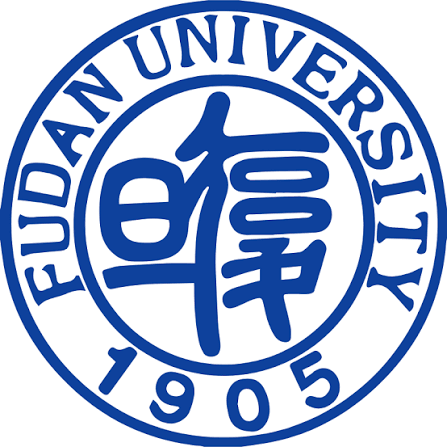}}}
\newcommand{\sysu}{\raisebox{-0.15em}{\includegraphics[height=1em]{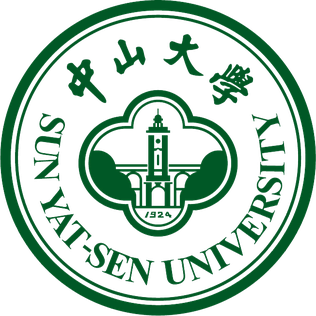}}}
\newcommand{\njnu}{\raisebox{-0.15em}{\includegraphics[height=1em]{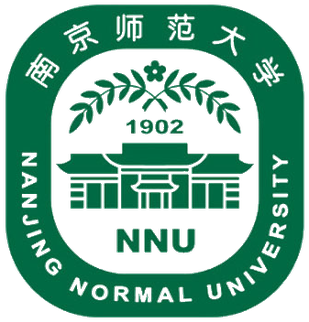}}}
\newcommand{\ucas}{\raisebox{-0.15em}{\includegraphics[height=1em]{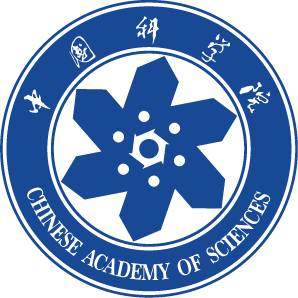}}}
\newcommand{\thu}{\raisebox{-0.15em}{\includegraphics[height=1em]{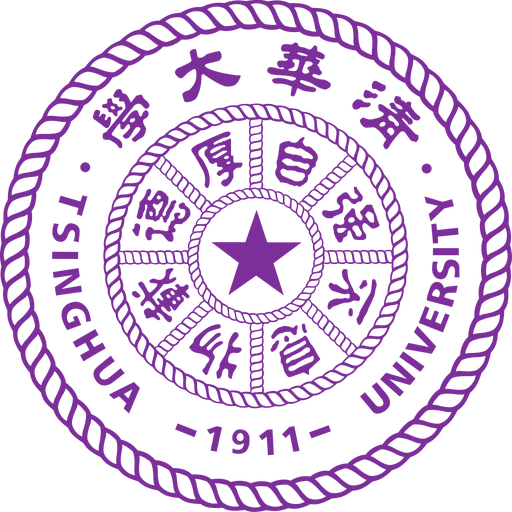}}}
\newcommand{\ustc}{\raisebox{-0.15em}{\includegraphics[height=1em]{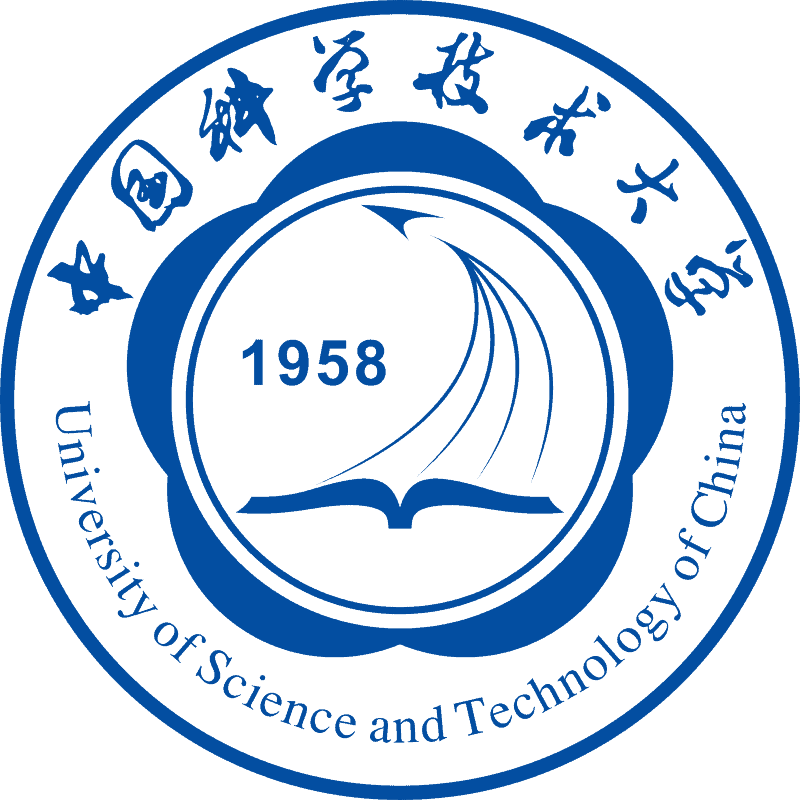}}}
\newcommand{\cuhk}{\raisebox{-0.15em}{\includegraphics[height=1em]{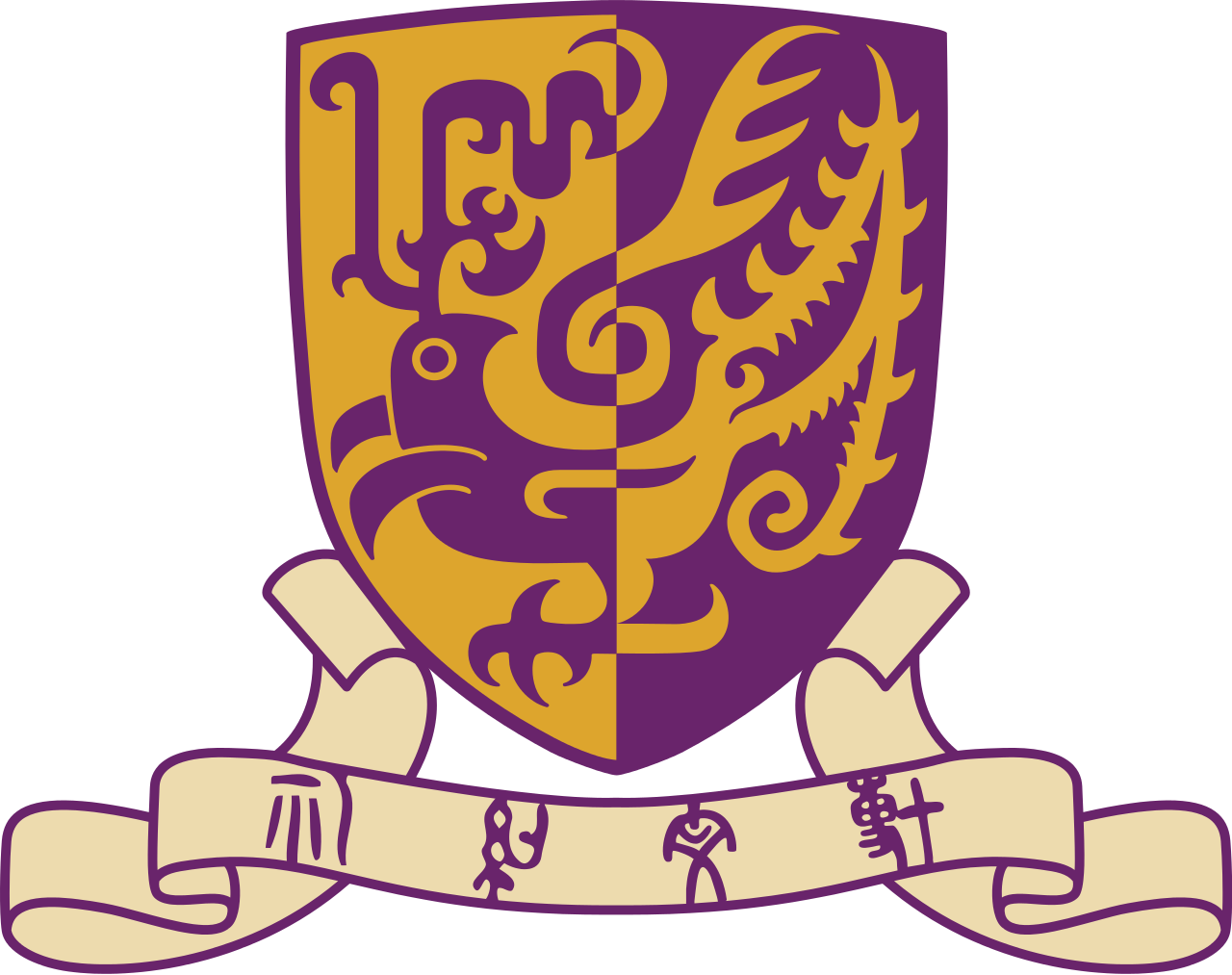}}}

\newcommand{\ghlink}{https://github.com/2en1th2/video-hybrid-attention/}
\newcommand{\hflink}{https://2en1th2.github.io/video-hybrid-attention/}
\def\confName{CVPR}
\def\confYear{2027}

\title{Improving Hybrid Attention for Efficient Autoregressive Video Generation}
\author{\textbf{Liuzhou Zhang}$^{*}$~~
\textbf{Disen Lan}$^{*\dagger}$~~
\textbf{Harold H. Chen}$^{*}$~~
\textbf{Yuanlei Wang}~~
\textbf{Jingwen Wu}\\
\textbf{Kexu Cheng}~~
\textbf{Zhenhao Zhang}~~
\textbf{Haoqin Hong}~~
\textbf{Xinye Li}~~
\textbf{Harry Yang}$^{\ddagger}$\\
[4pt]
$^{*}$Equal Contribution~~
$^{\dagger}$Project Lead~~
$^{\ddagger}$Corresponding Author\\
[3pt]
\hkust~HKUST~
\fdu~FDU~
\sysu~SYSU~
\njnu~NJNU~
\ucas~UCAS~
\thu~THU~
\ustc~USTC~
\cuhk~CUHK\\
}
\makeatletter
\g@addto@macro\@maketitle{\noindent\begin{minipage}{\textwidth}
\centering
\vspace{-1.6em}
\captionsetup{hypcap=false}
\includegraphics[width=\linewidth]{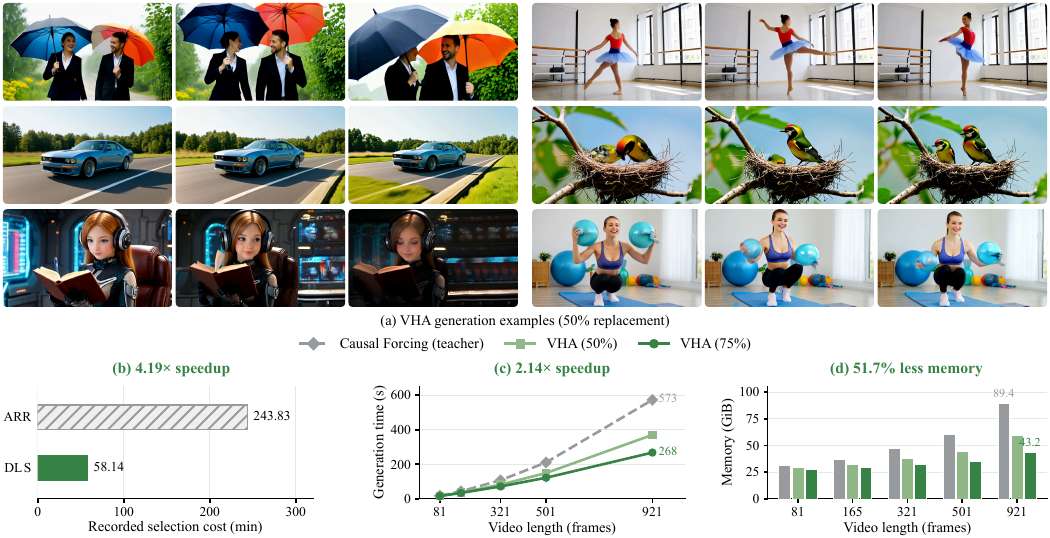}
\vspace{-1.6em}
\captionof{figure}{\textbf{Overview of qualitative results and efficiency of our proposed \archname{} and \selectname{}.}
(\textbf{\textit{a}}) Samples generated by \archname{} (50\% replacement).
(\textbf{\textit{b}}) Our \selectfullname{} (\selectname{}) cuts selection time by \textbf{$4.19\times$} over the isolated layer-ranking baseline (ARR).
(\textbf{\textit{c}}, \textbf{\textit{d}}) At 921 frames (75\% replacement), \archname{} accelerates generation by \textbf{$2.14\times$} and reduces peak memory by \textbf{$51.7\%$} over Causal Forcing \citep{zhu2026causal}.}
\label{fig:teaser}
\end{minipage}
\par\vspace{18pt}
}
\makeatother
\begin{document}
\maketitle

\begin{abstract}
Hybrid attention bounds the growing key-value cache in autoregressive video generation, yet adapting pretrained models without training from scratch hinges on two challenges: (\textbf{i}) aligning compact memory updates with chunk-wise generation, and (\textbf{ii}) selecting which layers to replace without compounding errors across depth. We propose \textbf{Video Hybrid Attention (VHA)}, which pairs an overlapping local softmax window with joint multi-frame memory updates. Rather than updating memory frame by frame, VHA constrains a shared-prior state jointly across correlated outgoing frames via a single linear solve, removing sequential write-order dependence while preserving temporal position. To select replacement layers under an exact budget, we introduce \textbf{Discrete Layer Selection (DLS)}, which optimizes discrete layer sets through full-network feature alignment to capture cross-layer interactions rather than scoring layers in isolation. Combined with three-stage distillation, VHA and DLS preserve teacher quality at 50\% replacement on VBench Short and Long, while a nominal 75\% budget achieves a 2.14$\times$ speedup and 51.7\% peak memory reduction at 921 frames alongside a 4.19$\times$ faster layer selection.
\faGlobe~\href{\hflink}{Project Page} \& \faGithub~\href{\ghlink}{Code}
\end{abstract}

\section{Introduction}
\label{sec:intro}

Autoregressive (AR) video generation produces video content sequentially, offering a natural modeling paradigm for long-horizon video generation and supporting streaming and interactive applications~\citep{yin2025causvid,huang2025selfforcing,zhu2026causal,yang2025longlive,chen2026longlive}. Maintaining temporal consistency over extended durations requires effective access to historical context. However, full-history softmax attention~\citep{vaswani2017attention} incurs a growing key-value (KV) cache and increasing computational costs as generation progresses, limiting inference efficiency and scalability.

To address these limitations, recent studies have explored efficient attention mechanisms for AR video generation. Windowed and sparse attention reduce computational costs by restricting attention to local contexts or selected historical tokens~\citep{yang2025longlive,lv2026light,xu2026sparse}, potentially limiting access to relevant distant information. Linear RNN offers an alternative by compressing historical information into a fixed-size recurrent memory state~\citep{chen2026past,chen2025sanavideo}, but such compact representations may struggle to preserve the fine-grained spatio-temporal interactions required for high-quality video generation. Hybrid attention therefore combines local softmax attention with linear RNN, preserving fine-grained local interactions while efficiently modeling long-range context~\citep{ghafoorian2026rehyat,chen2026rad,li2026arl2}. 

However, compressing historical frames into a fixed-size recurrent state shifts the key challenge from cache growth to how that state is updated as new frames arrive. Existing AR hybrid attention models with associative memory still rely on coarse scalar-gated recurrence~\citep{li2026arl2}. While Video DeltaNet~\citep{xi2026video} integrates channel-wise forgetting~\citep{kimi2025linear} with intra-frame joint key-value fitting, it targets bidirectional full-video diffusion rather than causal generation. In chunk-wise AR video generation, consecutive frames share persistent subjects and continuous motion as they are denoised in blocks and exit the local window together. Adapting joint memory updates to this setting requires extending them from single frames to the entire correlated outgoing group, while isolating iterative denoising and retained overlap frames from memory commits.

To this end, we introduce \textbf{Video Hybrid Attention (VHA)}, which pairs an overlapping local softmax window with multi-frame joint memory updates. Its local branch attends to the current chunk and preceding overlap frames for spatial detail and cross-chunk continuity, while a recurrent branch summarizes earlier history in a fixed-size state and adds a gated readout to the local output. When frames leave the local window, VHA uses channel-wise forgetting to regulate historical retention and solves a joint key-value fitting objective across the entire outgoing group, allowing correlated frames to constrain the state update together in a single linear solve. During inference, denoising steps read the pre-update cache without modifying it. Once a clean chunk is obtained, VHA shifts the local cache to its trailing overlap frames and jointly commits all frames departing the window, keeping local context and compressed memory disjoint without noisy or duplicate writes.

To deploy VHA on a pretrained AR video diffusion model without training from scratch, we adopt a three-stage conversion pipeline consisting of per-layer initialization, fixed-budget \textbf{\selectfullname{}} (\textbf{\selectname{}}), and end-to-end distillation. Rather than scoring layers in isolation~\citep{li2026arl2} or blending attention branches continuously~\citep{huang2026linvideo}, this selection stage optimizes layer scores over discrete hybrid networks under the exact replacement budget by aligning layer-wise representations with the frozen teacher, capturing cross-layer error propagation without a discretization mismatch.

In summary, our contributions are as follows:
\begin{itemize}[leftmargin=1.4em,itemsep=2pt,topsep=3pt]
    \item[\ding{182}] \textbf{Hybrid Attention Design.} We propose VHA for chunk-wise AR video generation, extending joint key-value updates from single frames to correlated outgoing frames alongside an overlapping local softmax window to balance historical retention and multi-frame writes.
    \item[\ding{183}] \textbf{Post-Training Conversion.} We develop a three-stage post-training conversion pipeline that adapts pretrained AR video models without training from scratch, using exact-budget discrete layer selection to capture cross-layer dependencies while avoiding continuous-branch relaxation.
    \item[\ding{184}] \textbf{Experimental Validation.} Across standard and long-horizon benchmarks, VHA preserves teacher-level visual quality with up to $2.14\times$ speedup and $51.7\%$ memory reduction at long sequence lengths, while discrete selection consistently outperforms prior layer-selection baselines across hybrid architectures.
\end{itemize}

\section{Related Work}
\label{sec:related_work}

\paragraph{Autoregressive Video Generation.}
Autoregressive (AR) video diffusion enables streaming generation via frame- or chunk-wise prediction. Early efforts bridge diffusion denoising and sequence modeling through nonuniform noise schedules and variable-history conditioning \cite{chen2024diffusionforcing,xie2024progressive,song2025dfot}, which MAGI-1 \citep{sandai2025magi1} and SkyReels-V2 \citep{chen2025skyreels} further scale to long-horizon generation. Subsequent work improves inference speed and rollout stability by distilling few-step generators \cite{yin2025causvid,zhu2026causal}, training on model-generated histories to close the train-test gap \cite{huang2025selfforcing}, and incorporating rolling denoising or long-context supervision \cite{liu2025rollingforcing,yang2025longlive,chen2026contextforcing}. While these advances target schedules and training objectives, most still rely on full-history softmax attention with a growing KV cache. In contrast, we target the underlying attention mechanism to preserve local fidelity while compressing long-range history.

\begin{figure*}[t]
\centering
\includegraphics[width=\textwidth]{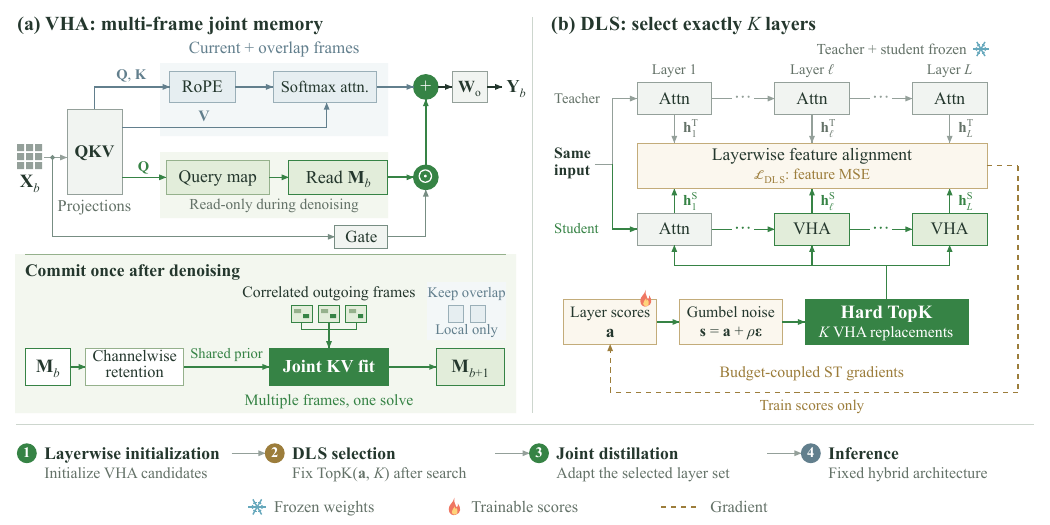}
\vspace{-1.2em}
\caption{\textbf{Overview of \archname{} and \selectname{}.}
(\textbf{\textit{a}}) \archname{} keeps memory read-only during denoising, retains overlap locally, and commits outgoing clean frames via a single joint solve with channel-wise retention.
(\textbf{\textit{b}}) \selectname{} learns layer scores by aligning frozen teacher--student features under an exact Top-$K$ budget.
(\textbf{\textit{Bottom}}) conversion-to-inference pipeline (schematic layer choices).}
\label{fig:overview}
\end{figure*}

\vspace{-1em}
\paragraph{Efficient Attention for Video Generation.}
To reduce attention cost, sparse methods prune spatiotemporal interactions \cite{zhang2025sta,xi2025svg,zhang2025vsa} and cache compression shrinks stored AR history \cite{samuel2026fastar,ji2026forcingkv, chen2026past}, though both can discard distant context. Alternatively, linear and hybrid attention compress history into fixed-size recurrent states \cite{yang2025gated,kimi2025linear,chen2025sanavideo,chen2026sanavideo2,sla2025}. Among AR hybrid models, ARL$^2$ \citep{li2026arl2} and RAD \citep{chen2026rad} pair local attention with scalar-gated cross-frame memory, SANA-WM \cite{zhu2026sanawm} uses explicit frame-wise gated delta updates, and Video DeltaNet \cite{xi2026video} performs intra-frame joint fitting for bidirectional diffusion. For post-training conversion, attention distillation \cite{zhang2024hedgehog,zhang2024lolcats,ghafoorian2025surgery,huang2026linvideo} selects replacement layers via isolated sensitivity scoring \cite{li2026arl2,ghafoorian2025surgery} or continuous branch mixing \cite{huang2026linvideo}. Unlike these designs, {\archname} aligns memory updates with chunk-wise generation via multi-frame joint fitting under a shared prior, while {\selectname} optimizes exact-budget discrete layer sets through full-network representation alignment.

\section{Method}
\label{sec:method}

Preserving teacher quality when converting a pretrained AR video model depends on \ding{192}~how each replaced layer compresses chunk-wise history without losing temporal fidelity, and \ding{193}~which layers are replaced without compounding errors across depth. To this end, \archname{} and \selectname{} pair joint multi-frame memory updates with full-network alignment, connected via initialization and distillation.

\subsection{Preliminaries}
\label{sec:preliminaries}

Consider an AR video model generating chunks of $C$ latent frames with $U$ spatial tokens per frame. For chunk index $b \ge 0$, input features are $\mathbf{X}_{b}\in\mathbb{R}^{CU\times d}$ with hidden width $d$ and $H$ heads of width $d_{\mathrm{h}}=d/H$. Layer and head indices are omitted unless needed.

\vspace{-1em}
\paragraph{Chunk-Causal Attention.}
Let $\mathbf{Q}_{b},\mathbf{K}_{b},\mathbf{V}_{b}\in\mathbb{R}^{CU\times d_{\mathrm{h}}}$ denote the per-head queries, keys, and values from the backbone projections, where queries and keys retain their normalization and positional encoding. Concatenating keys and values up to chunk $b$ yields $\mathbf{K}_{\leq b}$ and $\mathbf{V}_{\leq b}$, and full-history chunk-causal attention computes:
\setlength\abovedisplayskip{3.4pt}
\setlength\belowdisplayskip{3.4pt}
\begin{equation}
\mathbf{O}_{b}^{\mathrm{soft}}=
\operatorname{softmax}\!\left(
\frac{\mathbf{Q}_{b}\mathbf{K}_{\leq b}^{\top}}{\sqrt{d_{\mathrm{h}}}}
\right)\mathbf{V}_{\leq b}.
\end{equation}
While queries attend to the entire current chunk and all preceding chunks without leaking future chunks, both the cached history $(\mathbf{K}_{\leq b}, \mathbf{V}_{\leq b})$ and the attention retrieval cost grow linearly with the number of generated chunks.

\vspace{-1em}
\paragraph{Linear Attention.}
To bound memory and computation, linear attention compresses historical key-value associations into a fixed-size recurrent state $\mathbf{M}_{b}\in\mathbb{R}^{d_{\mathrm{h}}\times d_{\mathrm{h}}}$ prior to chunk $b$ (with $\mathbf{M}_{0}=\mathbf{0}$). For mapped queries $\widehat{\mathbf{Q}}_{b}\in\mathbb{R}^{CU\times d_{\mathrm{h}}}$, the unnormalized historical readout is:
\begin{equation}
\mathbf{R}_{b}=\frac{\widehat{\mathbf{Q}}_{b}\mathbf{M}_{b}}{\sqrt{d_{\mathrm{h}}}}.
\label{eq:memory_read}
\end{equation}
Under finite capacity, historical fidelity hinges on how outgoing context is committed into $\mathbf{M}_{b}$. Rather than updating $\mathbf{M}_{b}$ via frame-wise scalar recurrence, \archname{} pairs this recurrent readout with an overlapping local softmax window and updates $\mathbf{M}_{b}$ jointly across outgoing frames.

\subsection{\archname{}: Joint Historical Memory}
\label{sec:vha}

As illustrated in Figure~\ref{fig:overview} (\textit{a}), \archname{} pairs an overlapping local softmax window with a fixed-size recurrent state. To align with chunk-wise generation, memory remains read-only throughout denoising, and correlated outgoing frames are committed jointly in a single solve.

\vspace{-1em}
\paragraph{Hybrid Local-Memory Readout.}
To balance fine-grained spatial detail with long-range context, the local window spans the current chunk and up to $O$ preceding clean frames ($0\leq O<C$), while the recurrent memory summarizes all earlier frames. Local keys and values $(\mathbf{K}_{\mathrm{loc},b},\mathbf{V}_{\mathrm{loc},b})$ yield local attention $\mathbf{L}_{b}$, which is fused with the gated historical readout $\mathbf{R}_{b}$:
\begin{equation}
\begin{aligned}
\mathbf{L}_{b}&=\operatorname{softmax}\!\left(
\frac{\mathbf{Q}_{b}\mathbf{K}_{\mathrm{loc},b}^{\top}}{\sqrt{d_{\mathrm{h}}}}
\right)\mathbf{V}_{\mathrm{loc},b},\\
\mathbf{Y}_{b}&=\operatorname{Concat}_{h=1}^{H}\!\left(
\mathbf{L}_{b,h}+\mathbf{g}_{b,h}\odot\mathbf{R}_{b,h}
\right)\mathbf{W}_{\mathrm{o}},
\end{aligned}
\end{equation}
where $h$ indexes heads, $\mathbf{W}_{\mathrm{o}}\in\mathbb{R}^{d\times d}$ is the output projection, and $\mathbf{g}_{b,h}$ is the $h$-th column of the learned gate $\operatorname{sigmoid}(\mathbf{X}_{b}\mathbf{W}_{\mathrm{g}})$ with $\mathbf{W}_{\mathrm{g}}\in\mathbb{R}^{d\times H}$ ($\odot$ broadcasts over value channels).

To construct $\mathbf{R}_{b}$, per-head linear maps $\phi_{\mathrm{q}},\phi_{\mathrm{k}},\phi_{\mathrm{v}}$ project the backbone queries, keys (prior to positional encoding), and values while preserving head width $d_{\mathrm{h}}$. Mapped queries and keys then receive RoPE at their original token positions followed by rowwise $\ell_{2}$ normalization, yielding $\widehat{\mathbf{Q}}_{b}$ and $\widehat{\mathbf{K}}_{b}$, while $\widehat{\mathbf{V}}_{b}=\phi_{\mathrm{v}}(\mathbf{V}_{b})$. Throughout iterative denoising of chunk $b$, $\widehat{\mathbf{Q}}_{b}$ reads the same pre-update state $\mathbf{M}_{b}$ via Eq.~\eqref{eq:memory_read} without modifying it, preventing noisy intermediate latents from corrupting history.

\vspace{-1em}
\paragraph{Shared Retention Prior.}
\label{sec:memory_write}
Once chunk $b$ is denoised, the prior overlap and new clean chunk form a combined local history: its trailing $O$ frames stay in the local window, and the remaining frames form the outgoing set $\mathcal{W}_{b}$ committed to memory once. Unlike Video DeltaNet~\cite{xi2026video}, which fits frames independently in bidirectional diffusion, or sequential AR updates that overwrite the prior after every frame, \archname{} lets correlated frames in $\mathcal{W}_{b}$ constrain a single state under a shared prior. For each $f\in\mathcal{W}_{b}$, the model predicts channelwise retention $\boldsymbol{\alpha}_{f}\in(0,1]^{d_{\mathrm{h}}}$ by spatially averaging token log-retention rates and exponentiating:
\begin{equation}
\overline{\mathbf{M}}_{b}=\operatorname{Diag}\!\left(
\bigodot_{f\in\mathcal{W}_{b}}\boldsymbol{\alpha}_{f}
\right)\mathbf{M}_{b}.
\end{equation}
This regulates forgetting per key channel rather than via a single scalar per head.


\vspace{-1em}
\paragraph{Joint Multi-Frame KV Fitting.}
For token $u\in\{1,\ldots,U\}$ in frame $f\in\mathcal{W}_{b}$ with features $\mathbf{x}_{f,u}\in\mathbb{R}^{d}$, a learned vector $\mathbf{w}_{\beta}\in\mathbb{R}^{d}$ predicts write weight $\beta_{f,u}=\operatorname{sigmoid}(\mathbf{w}_{\beta}^{\top}\mathbf{x}_{f,u})$, forming $\boldsymbol{\beta}_{f}\in(0,1)^{U}$ and $\mathbf{B}_{f}=\operatorname{Diag}(\boldsymbol{\beta}_{f})\in\mathbb{R}^{U\times U}$. Given mapped keys and values $\widehat{\mathbf{K}}_{f},\widehat{\mathbf{V}}_{f}\in\mathbb{R}^{U\times d_{\mathrm{h}}}$, all outgoing frames jointly update the state via:
\begin{equation}
\begin{split}
\mathbf{M}_{b+1}=&\operatorname*{arg\,min}_{\mathbf{M}\in\mathbb{R}^{d_{\mathrm{h}}\times d_{\mathrm{h}}}}\;
\frac{1}{2}\left\|\mathbf{M}-\overline{\mathbf{M}}_{b}\right\|_{\mathrm{F}}^{2}\\
&+\frac{1}{2}\sum_{f\in\mathcal{W}_{b}}
\left\|\mathbf{B}_{f}^{1/2}
\bigl(\widehat{\mathbf{K}}_{f}\mathbf{M}-\widehat{\mathbf{V}}_{f}\bigr)
\right\|_{\mathrm{F}}^{2}.
\end{split}
\label{eq:joint_update_objective}
\end{equation}
Defining the aggregate key Gram matrix $\mathbf{S}_{b}$ and key-value matrix $\mathbf{P}_{b}$ as:
\begin{equation}
\begin{aligned}
\mathbf{S}_{b}&=\sum_{f\in\mathcal{W}_{b}}
\widehat{\mathbf{K}}_{f}^{\top}\mathbf{B}_{f}\widehat{\mathbf{K}}_{f},\\
\mathbf{P}_{b}&=\sum_{f\in\mathcal{W}_{b}}
\widehat{\mathbf{K}}_{f}^{\top}\mathbf{B}_{f}\widehat{\mathbf{V}}_{f},
\end{aligned}
\end{equation}
the unique closed-form solution satisfies:
\begin{equation}
(\mathbf{I}_{d_{\mathrm{h}}}+\mathbf{S}_{b})\mathbf{M}_{b+1}
=\overline{\mathbf{M}}_{b}+\mathbf{P}_{b},
\label{eq:joint_update_solution}
\end{equation}
where $\mathbf{I}_{d_{\mathrm{h}}}+\mathbf{S}_{b}$ is positive definite, enabling a single linear solve per head to incorporate the entire group's associations. \par The outgoing group jointly constrains one retained prior. Unlike sequential fitting, this avoids letting earlier writes alter later ones, while temporal information remains in the keys.

\vspace{-1em}
\paragraph{Order Invariance and Disjoint Commits.} Since both the elementwise retention product and group summations over $f\in\mathcal{W}_{b}$ are commutative, the update is invariant to frame processing order while preserving temporal awareness via original-position RoPE, thereby eliminating sequential-write bias without discarding temporal structure. Moreover, committing only clean post-denoising frames while excluding the $O$ retained overlap frames keeps the local context and compressed history strictly disjoint, preventing both noisy and duplicate writes.

\subsection{Post-Training Conversion Pipeline}
\label{sec:conversion}

To deploy \archname{} onto a frozen causal teacher with $L$ layers $\{\mathcal{A}_{\ell}\}_{\ell=1}^{L}$ and candidates $\{\mathcal{G}_{\ell}\}_{\ell=1}^{L}$, we use a three-stage conversion pipeline (Fig.~\ref{fig:overview}, bottom).

\vspace{-0.8em}
\paragraph{Stage 1: Per-Layer Candidate Initialization.}
\label{sec:distillation}
Each module $\mathcal{G}_{\ell}$ is first trained independently to match its original attention operator $\mathcal{A}_{\ell}$ on teacher inputs $\mathbf{X}_{\ell}^{\mathrm{T}}$:
\begin{equation}
\mathcal{L}_{\mathrm{init},\ell}=\mathbb{E}\bigl[
\tfrac{1}{|\mathcal{A}_{\ell}(\mathbf{X}_{\ell}^{\mathrm{T}})|}
\|\mathcal{G}_{\ell}(\mathbf{X}_{\ell}^{\mathrm{T}})
-\operatorname{sg}(\mathcal{A}_{\ell}(\mathbf{X}_{\ell}^{\mathrm{T}}))\|_{\mathrm{F}}^{2}
\bigr],
\label{eq:init_loss}
\end{equation}
where $\operatorname{sg}[\cdot]$ stops gradients and $|\cdot|$ counts scalar entries. Alignment is computed after $\mathbf{W}_{\mathrm{o}}$ and before residual addition; subsequent teacher layers receive teacher outputs so candidates do not interfere. Copied projections and QK-RMSNorm remain frozen, while only VHA feature maps, retention/write parameters, and readout gates are updated.

\vspace{-0.8em}
\paragraph{Stage 2: \selectfullname{} (\selectname{}).}
\label{sec:das}
Replacing attention alters activations entering downstream blocks. Rather than scoring layers in isolation~\citep{li2026arl2} or blending branches continuously~\citep{huang2026linvideo}, \selectname{} optimizes discrete hybrid networks under an exact budget $K$ ($0<K<L$). Given a binary vector $\mathbf{z}\in\{0,1\}^{L}$ with $\sum_{\ell=1}^{L}z_{\ell}=K$, each layer activates a single branch, $\widetilde{\mathcal{A}}_{\ell}(\mathbf{X};z_{\ell})=(1-z_{\ell})\mathcal{A}_{\ell}(\mathbf{X})+z_{\ell}\mathcal{G}_{\ell}(\mathbf{X})$. Freezing the teacher, backbone, and Stage-1 candidates, we optimize zero-initialized scores $\mathbf{a}\in\mathbb{R}^{L}$ by adding annealed i.i.d.\ standard Gumbel noise $\mathbf{s}=\mathbf{a}+\rho\boldsymbol{\epsilon}$ ($\rho\geq 0$) to form hard decisions $z_{\ell}^{\mathrm{hard}}=\mathbb{I}\{\ell\in\operatorname{TopK}(\mathbf{s},K)\}$ and straight-through (ST) surrogates with bisection-solved threshold $\eta$ and temperature $T>0$:
\begin{equation}
\begin{aligned}
q_{\ell}&=\operatorname{sigmoid}\!\left(\frac{s_{\ell}-\eta}{T}\right), \qquad \sum_{\ell=1}^{L}q_{\ell}=K,\\
z_{\ell}^{\mathrm{ST}}&=z_{\ell}^{\mathrm{hard}}+q_{\ell}-\operatorname{sg}(q_{\ell}).
\end{aligned}
\end{equation}
Every forward pass executes exactly $K$ replacements, routing input gradients only through the active branch. Setting $\gamma_{i}=q_{i}(1-q_{i})$, implicit differentiation of $\sum_{\ell=1}^{L}q_{\ell}=K$ yields the coupled Jacobian
\begin{equation}
\frac{\partial q_{i}}{\partial a_{j}}=\frac{1}{T}\!\left(
\gamma_{i}\delta_{ij}-\frac{\gamma_{i}\gamma_{j}}{\sum_{r=1}^{L}\gamma_{r}}
\right),
\label{eq:dls_jacobian}
\end{equation}
where $\delta_{ij}$ is the Kronecker delta and the second term enforces competition across layers without auxiliary sparsity or binarization regularizers. On identical noisy inputs, timesteps, and text conditioning $\mathbf{y}$, \selectname{} aligns Transformer-block outputs $\mathbf{h}_{\ell,n}^{\mathrm{S}}(\mathbf{z}^{\mathrm{ST}}),\mathbf{h}_{\ell,n}^{\mathrm{T}}\in\mathbb{R}^{d}$ across all $L$ layers and $N$ batch tokens:
\begin{equation}
\mathcal{L}_{\mathrm{\selectname}}=
\mathbb{E}\bigl[
\tfrac{1}{LN}\textstyle\sum_{\ell,n}
\|\mathbf{h}_{\ell,n}^{\mathrm{S}}(\mathbf{z}^{\mathrm{ST}})
-\operatorname{sg}(\mathbf{h}_{\ell,n}^{\mathrm{T}})\|_{2}^{2}
\bigr],
\label{eq:das_alignment}
\end{equation}
capturing cross-layer error propagation without generating candidate videos. After search, noise is removed and $\mathcal{S}^{\star}=\operatorname{TopK}(\mathbf{a},K)$ is fixed, avoiding any discretization mismatch. \par Full-network alignment evaluates these competing replacements together, favoring compatible layer sets over independently accurate modules.

\vspace{-0.8em}
\paragraph{Stage 3: Joint Network Distillation.}
With $\mathcal{S}^{\star}$ fixed, we load Stage-1 candidates at layers $\ell\in\mathcal{S}^{\star}$ and retain $\mathcal{A}_{\ell}$ elsewhere. Teacher-generated clean latents are noised into $\mathbf{x}_{\boldsymbol{\tau}}$ at chunk-wise timesteps $\boldsymbol{\tau}$, and student and teacher velocity predictions $\mathbf{v}^{\mathrm{S}}(\mathbf{x}_{\boldsymbol{\tau}},\boldsymbol{\tau},\mathbf{y})$ and $\mathbf{v}^{\mathrm{T}}(\mathbf{x}_{\boldsymbol{\tau}},\boldsymbol{\tau},\mathbf{y})$ are aligned across all frames and coordinates:
\begin{equation}
\mathcal{L}_{\mathrm{joint}}=\mathbb{E}\bigl[
\tfrac{1}{|\mathbf{v}^{\mathrm{T}}|}
\|\mathbf{v}^{\mathrm{S}}
-\operatorname{sg}(\mathbf{v}^{\mathrm{T}})\|_{\mathrm{F}}^{2}
\bigr].
\label{eq:joint_loss}
\end{equation}
Only the selected VHA modules and LoRA adapters in their layers' attention projections and FFNs are trained, keeping the teacher and unselected layers frozen. This joint stage co-adapts the selected replacements to one another's feature distributions without training from scratch.

\section{Experiments}
\label{sec:experiments}

\begin{table}[t]
  \centering
  \caption{\textbf{Visual quality comparisons.} \textbf{Bold} and \underline{underlined} denote the best and second-best results within each replacement budget.}
  \vspace{-0.7em}
  \label{tab:quality}
  \small
  \setlength{\tabcolsep}{8pt}
  \renewcommand{\arraystretch}{1.2}
  \begin{tabular}{lrrrr}
    \hlineB{2.5}
    \multirow{2}{*}{\tblhead{Method}} & \multicolumn{2}{c}{\tblhead{Short $\uparrow$}} & \multicolumn{2}{c}{\tblhead{Long $\uparrow$}} \\
    \cmidrule(lr){2-3}\cmidrule(lr){4-5}
    & \tblhead{ARR} & \tblhead{\selectname{}} & \tblhead{ARR} & \tblhead{\selectname{}} \\
    \hlineB{1.5}
    \tblours\multicolumn{5}{l}{\textit{Teacher (Full Attention)}} \\
    Causal Forcing \citep{zhu2026causal} & \multicolumn{2}{c}{87.52} & \multicolumn{2}{c}{86.87} \\
    \hline
    \tblours\multicolumn{5}{l}{\textit{50\% Layer Replacement (15 / 30 layers)}} \\
    \hhbaseline{} \citep{huang2026linvideo} & 84.93 & 85.26 & 82.18 & 82.23 \\
    \fgdnbaseline{} \citep{zhu2026sanawm} & 86.78 & 86.84 & 84.59 & 85.16 \\
    ARL$^2$ \citep{li2026arl2} & 86.70 & 87.15 & 85.16 & \underline{86.12} \\
    \vdabaseline{} \citep{xi2026video} & 86.56 & \underline{87.25} & 85.20 & 86.01 \\
    \textbf{\archname{} (Ours)} & 87.18 & \textbf{87.83} & 86.04 & \textbf{86.68} \\
    \hline
    \tblours\multicolumn{5}{l}{\textit{75\% Layer Replacement (23 / 30 layers)}} \\
    \hhbaseline{} \citep{huang2026linvideo} & 84.42 & 84.57 & 81.84 & 81.64 \\
    \fgdnbaseline{} \citep{zhu2026sanawm} & 86.51 & 86.67 & 83.48 & 83.86 \\
    ARL$^2$ \citep{li2026arl2} & 85.87 & 86.24 & 84.32 & 84.68 \\
    \vdabaseline{} \citep{xi2026video} & 86.11 & \underline{87.14} & \underline{84.98} & 84.36 \\
    \textbf{\archname{} (Ours)} & 86.52 & \textbf{87.23} & 84.01 & \textbf{85.03} \\
    \hlineB{2.5}
  \end{tabular}
  \vspace{-0.6em}
\end{table}

\begin{table*}[t]
  \centering
  \caption{\textbf{Evaluation of inference efficiency across video lengths.} Evaluated at $832\times480$ on four GPUs with {\selectname{}} layer selection. Latency includes denoising and VAE decoding; speedup is relative to Causal Forcing at 921 frames. \textbf{Bold} and \underline{underlined} denote the best and second-best results within each replacement budget.}
  \vspace{-0.7em}
  \label{tab:efficiency}
  \small
  \setlength{\tabcolsep}{11.6pt}
  \renewcommand{\arraystretch}{1.2}
  \begin{tabular}{lcccccc}
    \hlineB{2.5}
    \multirow{2}{*}{\tblhead{Method}} & \multicolumn{5}{c}{\tblhead{Generation Latency (s) $\downarrow$}} & \tblhead{Speedup $\uparrow$} \\
    \cmidrule(lr){2-6}\cmidrule(lr){7-7}
    & \tblhead{81 frames} & \tblhead{165 frames} & \tblhead{321 frames} & \tblhead{501 frames} & \tblhead{921 frames} & \tblhead{At 921 frames} \\
    \hlineB{1.5}
    \tblours\multicolumn{7}{l}{\textit{Teacher (Full Attention)}} \\
    Causal Forcing \citep{zhu2026causal} & 18.549 & 43.585 & 107.913 & 210.888 & 573.496 & 1.00$\times$ \\
    \hline
    \tblours\multicolumn{7}{l}{\textit{50\% Layer Replacement (15 / 30 layers)}} \\
    \hhbaseline{} \citep{huang2026linvideo} & \underline{17.860} & \underline{38.990} & \underline{87.212} & \underline{157.208} & \underline{382.128} & \underline{1.50$\times$} \\
    \fgdnbaseline{} \citep{zhu2026sanawm} & 18.590 & 40.508 & 89.950 & 161.760 & 390.240 & 1.47$\times$ \\
    ARL$^2$ \citep{li2026arl2} & 19.250 & 41.784 & 92.525 & 165.660 & 398.003 & 1.44$\times$ \\
    \vdabaseline{} \citep{xi2026video} & 18.997 & 41.389 & 91.829 & 164.553 & 395.564 & 1.45$\times$ \\
    \textbf{\archname{} (Ours)} & \textbf{16.447} & \textbf{36.352} & \textbf{82.285} & \textbf{149.601} & \textbf{370.503} & \textbf{1.55$\times$} \\
    \hline
    \tblours\multicolumn{7}{l}{\textit{75\% Layer Replacement (23 / 30 layers)}} \\
    \hhbaseline{} \citep{huang2026linvideo} & \underline{17.517} & \underline{36.559} & \underline{76.044} & \underline{128.468} & \underline{279.430} & \underline{2.05$\times$} \\
    \fgdnbaseline{} \citep{zhu2026sanawm} & 18.654 & 38.890 & 80.671 & 135.695 & 293.161 & 1.96$\times$ \\
    ARL$^2$ \citep{li2026arl2} & 19.698 & 40.995 & 84.641 & 141.855 & 304.710 & 1.88$\times$ \\
    \vdabaseline{} \citep{xi2026video} & 19.331 & 40.255 & 83.309 & 140.030 & 301.117 & 1.90$\times$ \\
    \textbf{\archname{} (Ours)} & \textbf{16.356} & \textbf{34.472} & \textbf{71.827} & \textbf{122.325} & \textbf{268.115} & \textbf{2.14$\times$} \\
    \hlineB{2.5}
  \end{tabular}
  \vspace{-0.6em}
\end{table*}

\subsection{Experimental Setup}

\paragraph{Baselines.}
Following prior works, we adopt Causal Forcing \cite{zhu2026causal} (Wan2.1-T2V-1.3B \cite{wan2025}; 30 layers, 3-frame chunks, 1-frame overlap) as the common backbone for a fair comparison. We compare across:
\ding{182} \textbf{attention architectures:} ARL$^2$ \cite{li2026arl2} (local softmax + scalar-gated memory), \vdabaseline{} \cite{xi2026video} (implicit frame-wise delta), \fgdnbaseline{} \cite{zhu2026sanawm} (SANA-WM explicit gated delta), and \hhbaseline{} \cite{huang2026linvideo} (Hedgehog \cite{zhang2024hedgehog} linear attention), all adapted to the same backbone under identical conversion training;
\ding{183} \textbf{layer selection:} {\selectname} versus Attention Recovery Rate (ARR) \cite{li2026arl2} at 50\% (15 layers) and nominal 75\% (23 layers) budgets. Unless noted otherwise, {\archname} uses {\selectname}.

\vspace{-1em}
\paragraph{Evaluation.}
We evaluate \archname{} across two complementary aspects:
\ding{192} \textit{Visual Quality:} the mean of five normalized scores (subject consistency, background consistency, motion smoothness, aesthetic quality, and imaging quality) on VBench \cite{huang2024vbench} (Short) and VBench Long \cite{huang2025vbenchpp} (Long);
\ding{193} \textit{Efficiency:} wall-clock latency (first denoising step through VAE decoding) across 81-921 frames at $832\times480$ on four GPUs.

\vspace{-1em}
\paragraph{Implementation Details.}
Weight training in Stages 1 and 3 uses AdamW ($\text{lr}=10^{-4}$, 100 warmup steps, cosine decay): (\textbf{\textit{i}}) \textit{Stage 1 (Initialization):} 6,000 steps per candidate on 50k training and 1k validation prompts deduplicated from VidProM \cite{wang2024vidprom}; (\textbf{\textit{ii}}) \textit{Stage 3 (Joint distillation):} 6,000 steps over 21 latent frames using 3,000 teacher latents with LoRA (rank 16, scale 32).
The supplementary material gives the training protocol in Sec.~B and the quality evaluation protocol in Sec.~C.

\subsection{Main Results}

\begin{figure*}[t]
  \centering
  \vspace{-0.6em}
  \includegraphics[width=\textwidth]{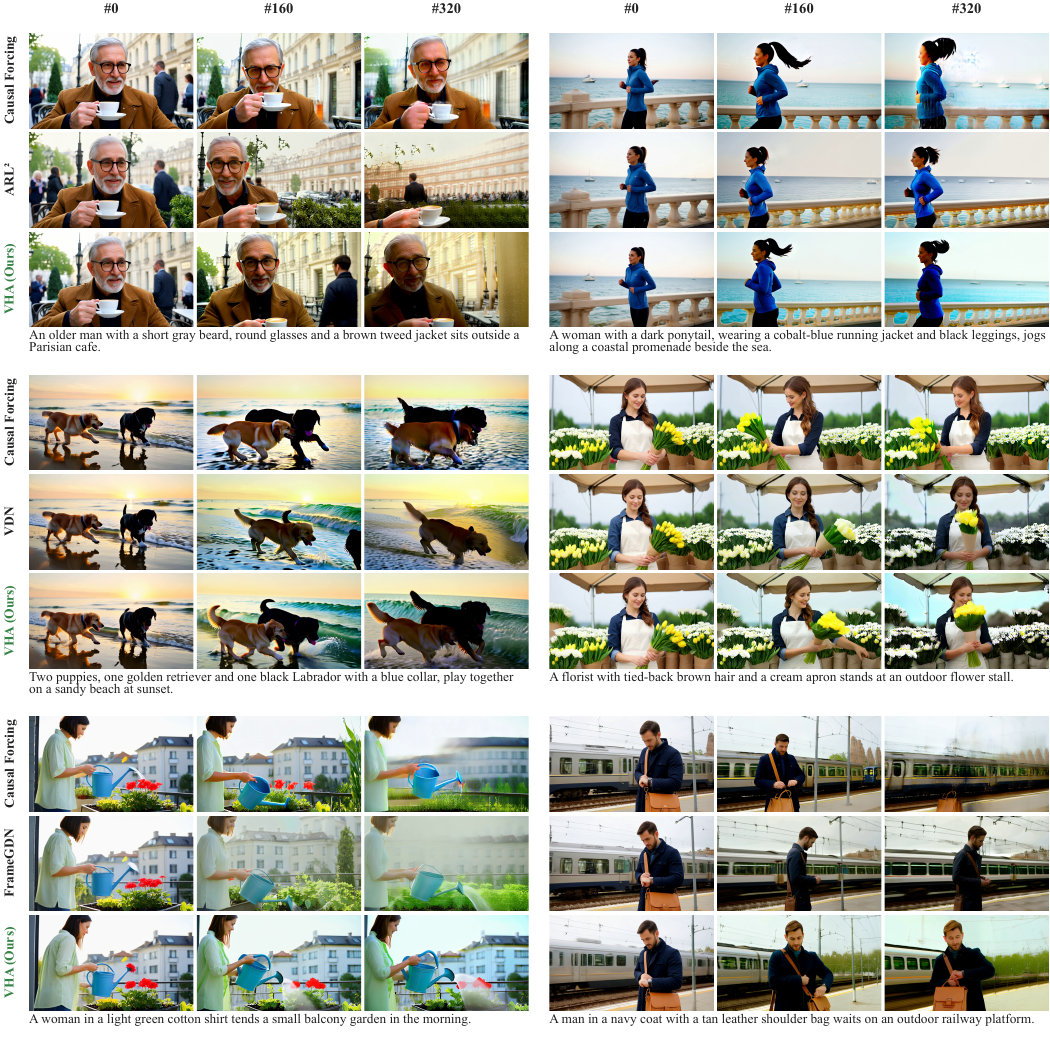}
  \vspace{-2.8em}
  \caption{\textbf{Qualitative comparisons of \archname{}.}
  All hybrid models use a 50\% \selectname{} replacement budget.}
  \label{fig:qualitative}
  \vspace{-0.6em}
\end{figure*}

We benchmark {\archname} against the Causal Forcing teacher and four hybrid/linear attention baselines on visual quality and inference efficiency, as shown in Tables~\ref{tab:quality}, \ref{tab:efficiency} and Figure~\ref{fig:qualitative}.

\vspace{-1em}
\paragraph{\archname{} retains full-attention fidelity and surpasses frame-wise hybrid designs.}
As shown in Table~\ref{tab:quality}, {\archname} at 50\% replacement closely matches the full-attention Causal Forcing teacher on both Short ($87.83$ \vs $87.52$) and Long ($86.68$ \vs $86.87$) benchmarks, while ranking first among all hybrid baselines under both $50\%$ and $75\%$ budgets. In particular, {\archname} (50\%) outperforms the strongest baseline on Short (\vdabaseline{}) by $+0.58$ points and on Long (ARL$^2$) by $+0.56$ points, underscoring the benefit of aligning memory updates with chunk-wise generation rather than frame-wise recurrence. Figure~\ref{fig:qualitative} further confirms this qualitatively: {\archname} preserves sharp subject and scene details, such as the cafe portrait, the runner's clothing, and the puppies' appearance, where competing baselines exhibit noticeable blurring or structural drift.


\setcounter{dbltopnumber}{1}

\vspace{-1em}
\paragraph{\archname{} unlocks scalable long-horizon speedups with a controllable quality-efficiency trade-off.}
Table~\ref{tab:efficiency} demonstrates that {\archname} achieves the lowest latency across all evaluated video lengths from 81 to 921 frames under both replacement budgets. At 321 frames, $50\%$ and $75\%$ replacement cut total generation time by $23.75\%$ ($82.285\,s$) and $33.44\%$ ($71.827\,s$) relative to Causal Forcing ($107.913\,s$), driven by $35.06\%$ and $49.87\%$ reductions in denoising time. At 921 frames, {\archname} scales up to $1.55\times$ ($50\%$) and $2.14\times$ ($75\%$) speedups alongside a $51.7\%$ peak memory reduction, offering a practical knob between strong quality preservation and maximum long-video throughput.


\subsection{Component Analysis of \archname}

\begin{figure*}[t]
  \centering
  \vspace{-0.4em}
  \includegraphics[width=\textwidth]{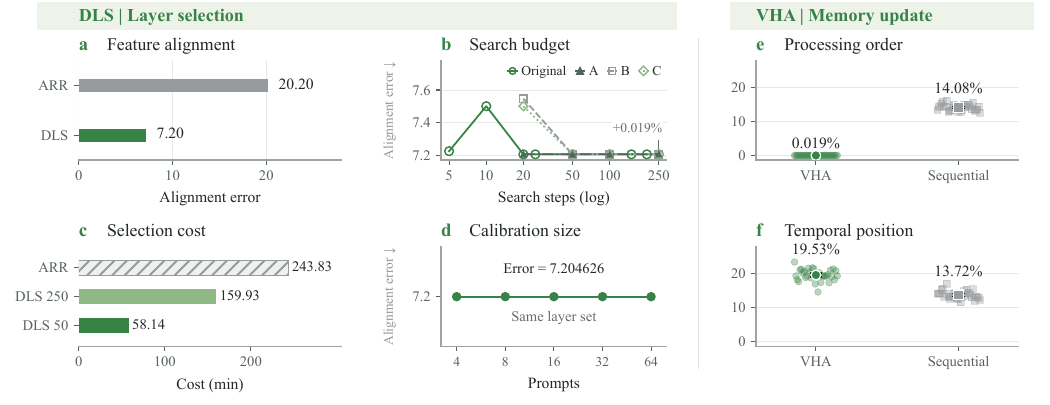}
  \vspace{-2.6em}
\caption{\textbf{Analysis of \selectname{} layer selection and \archname{} memory updates.}
(\textbf{\textit{a}}-\textbf{\textit{d}}) At a 50\% replacement budget, \selectname{} reduces alignment error and selection cost over ARR while remaining stable across search budgets and calibration sizes (4-64 prompts).
(\textbf{\textit{e}}, \textbf{\textit{f}}) Relative readout changes of \archname{} \vs\ sequential updates under permuted processing order and content--position assignments (32 prompts; markers and bars denote means and 95\% bootstrap CIs).}
  \label{fig:das-analysis}
\vspace{-0.2em}
\end{figure*}

To dissect {\archname}, we evaluate three independently trained structural ablations alongside inference-time memory removal under the same 15-layer {\selectname} configuration in Table~\ref{tab:ablation}, and probe memory-update behavior under write-order and position permutations in Figure~\ref{fig:das-analysis} (\textit{e}, \textit{f}).

\begin{table}[t]
  \centering
  \caption{\textbf{Component ablations.} $\dagger$: memory output is disabled only at inference; all other variants are independently trained.}
  \vspace{-0.7em}
  \label{tab:ablation}
  \small
  \setlength{\tabcolsep}{6pt}
  \renewcommand{\arraystretch}{1.2}
  \begin{tabularx}{\columnwidth}{>{\raggedright\arraybackslash}Xrr}
    \hlineB{2.5}
    \tblhead{Variant} & \tblhead{Short $\uparrow$} & \tblhead{Long $\uparrow$} \\
    \hlineB{1.5}
    w/o memory output$^\dagger$ & 87.10 & 85.44 \\
    \hline
    w/o temporal overlap & \underline{87.48} & \underline{86.52} \\
    w/ scalar decay & 87.16 & 85.85 \\
    w/ sequential updates & 87.43 & 86.40 \\
    \hline
    \tblours \textbf{\archname{} (50\%)} & \textbf{87.83} & \textbf{86.68} \\
    \hlineB{2.5}
  \end{tabularx}
  \vspace{-0.2em}
\end{table}

\vspace{-1em}
\paragraph{Fine-grained retention, joint commits, and local overlap synergistically preserve video quality.}
Table~\ref{tab:ablation} shows that channel-wise retention yields the largest gain over per-head scalar decay, improving Short and Long scores by $+0.67$ and $+0.83$ points through finer-grained forgetting within each head. Joint cross-frame commits outperform sequential frame-wise writes by $+0.40$ and $+0.28$ points, indicating that constraining memory jointly across correlated outgoing frames mitigates drift. Removing temporal overlap lowers scores by $0.35$ and $0.16$ points, reflecting the role of local cross-chunk continuity. Moreover, disabling the memory readout at inference drops the Long score from $86.68$ to $85.44$, verifying that {\archname} actively leverages compressed history rather than relying on local attention alone.



\vspace{-1em}
\paragraph{Joint commits decouple memory updates from write order while preserving temporal position.}
To verify alignment with chunk-wise generation, we apply two interventions to the trained model: permuting the write order of outgoing frames with RoPE positions intact, and reassigning frame content across temporal positions. As shown in Figure~\ref{fig:das-analysis} (\textit{e}, \textit{f}), reordering the processing sequence alters {\archname}'s memory readout by only $0.0187\%$ on average, an artifact that vanishes at higher numerical precision, compared to $14.08\%$ for sequential updates. Conversely, permuting content-position assignments shifts {\archname}'s readout by $19.53\%$, versus $13.72\%$ for sequential updates. Together, these results confirm that joint fitting mitigates arbitrary write-order dependence without discarding temporal order.



\subsection{Analysis of \selectname{}}

We further evaluate {\selectname} against ARR across ten architecture-budget combinations in Table~\ref{tab:quality}, and further analyze its pre-Stage2 alignment error, selection cost, search convergence, and calibration-data sensitivity at a $50\%$ replacement budget in Figure~\ref{fig:das-analysis} (\textit{a}-\textit{d}).

\vspace{-1em}
\paragraph{Joint layer selection generalizes across architectures by capturing cross-layer interactions.} As shown in Table~\ref{tab:quality}, {\selectname} outperforms ARR in all $10$ Short settings and $8$ out of $10$ Long settings, yielding paired mean gains of $+0.46$ and $+0.40$ points (with ARR remaining higher only on the $75\%$ Long configurations of \vdabaseline{} and \hhbaseline{}). When fixing the {\archname} candidate pool and $50\%$ budget in Figure~\ref{fig:das-analysis} (\textit{a}), {\selectname} lowers pre-Stage2 feature-alignment error from $20.20$ to $7.20$, a $64.3\%$ reduction. This suggests that evaluating layer sets jointly is critical: a layer's suitability depends not only on its isolated approximation error, but also on how neighboring replacements alter feature propagation across downstream layers in the hybrid network.



\vspace{-1em}
\paragraph{Direct feature alignment avoids costly candidate-video generation.}
Unlike ARR, which evaluates candidate positions via single-layer replacement and masking, \ie, requiring the generation and scoring of $732$ videos ($243.83$\,min), {\selectname} optimizes layer scores directly over intermediate teacher-student features. Figures~\ref{fig:das-analysis} (\textit{b}) and (\textit{c}) show that reducing the search budget from $250$ to $50$ steps preserves both the selected layer set and alignment error while cutting selection time from $159.93$ to $58.14$ minutes ($63.65\%$ reduction), achieving a $4.19\times$ speedup over ARR.




\vspace{-1em}
\paragraph{\selectname{} converges reliably under modest search and calibration budgets.}
Figures~\ref{fig:das-analysis} (\textit{b}) and (\textit{d}) examine robustness to calibration content and sample size. Although shorter runs for layer-selection vary across four distinct calibration groups, all groups converge to the identical layer set by $50$ steps and retain it at $100$ steps, with negligible error change up to $250$ steps. Moreover, with $50$ steps fixed, scaling calibration prompts from $4$ to $64$ yields the exact same selected layer set and alignment error, indicating that a small prompt set suffices for effective layer selection without heavy calibration overhead.

\section{Conclusion}
\label{sec:conclusion}
In this work, we introduce \archname{}, a hybrid attention operator tailored to chunk-wise autoregressive video generation. By pairing an overlapping local softmax window with channel-wise retention and joint multi-frame key-value fitting, \archname{} aligns history compression directly with chunk-level generation, eliminating sequential write-order bias while preserving temporal position and keeping local overlap strictly disjoint from compressed memory. To deploy VHA onto pretrained video models without training from scratch, we further design a three-stage post-training conversion pipeline centered on \selectfullname{} (\selectname{}), which optimizes exact-budget discrete layer sets via full-network feature alignment to account for cross-layer error propagation without candidate-video generation. Across short- and long-horizon benchmarks, our approach preserves teacher-level visual quality at $50\%$ replacement, scales to a $2.14\times$ speedup and $51.7\%$ peak memory reduction at $921$ frames under a nominal $75\%$ budget, and cuts layer-selection cost by $4.19\times$ while generalizing across hybrid architectures. Future work will explore larger video backbones and head-level budgets for minute-scale interactive generation.


{\small
\bibliographystyle{ieeenat_fullname}
\bibliography{references}
}

\clearpage
\appendix
\setcounter{page}{1}
\maketitlesupplementary

\setcounter{table}{0}
\setcounter{figure}{0}
\setcounter{equation}{0}
\renewcommand{\thetable}{S\arabic{table}}
\renewcommand{\thefigure}{S\arabic{figure}}
\renewcommand{\theequation}{S\arabic{equation}}

\section{Method Details and Derivations}
\label{sec:method-detail}

\subsection{Notation and Module Placement}
\label{sec:notation}
The backbone generates chunks of $C=3$ latent frames with $U=1560$ spatial tokens per frame.
Its hidden width is $d=1536$, split into $H=12$ heads of width $d_{\mathrm{h}}=128$, and the local window retains $O=1$ preceding clean frame.
Discrete Layer Selection (\selectname{}) identifies which layers to replace with Video Hybrid Attention (\archname{}). The remaining layers retain causal self-attention.
Layer indices are suppressed, and the recurrent state is written in the key-value orientation $\mathbf{M}_{b}\in\mathbb{R}^{d_{\mathrm{h}}\times d_{\mathrm{h}}}$ used by the implementation.
Table~\ref{tab:notation} collects the symbols used in the derivation.

\begin{table}[t]
  \centering
  \caption{Symbols used in the derivation. Shapes are per attention head.}
  \vspace{-0.7em}
  \label{tab:notation}
  \small
  \setlength{\tabcolsep}{4pt}
  \renewcommand{\arraystretch}{1.12}
  \begin{tabularx}{\columnwidth}{@{}l l X@{}}
    \toprule
    \rowcolor{TableHeader}
 \tblhead{Symbol} & \tblhead{Shape} & \tblhead{Meaning} \\
    \midrule
    $\mathbf{M}_{b}$ & $d_{\mathrm{h}}\times d_{\mathrm{h}}$ & memory before chunk $b$ (FP32) \\
    $\overline{\mathbf{M}}_{b}$ & $d_{\mathrm{h}}\times d_{\mathrm{h}}$ & retained memory before the joint write \\
    $\mathcal{W}_{b}$ & frame set & outgoing frames committed after chunk $b$ \\
    $\widehat{\mathbf{K}}_{f}$, $\widehat{\mathbf{V}}_{f}$ & $U\times d_{\mathrm{h}}$ & keys after mapping, rotary positional encoding (RoPE), and row-wise $\ell_{2}$ normalization; values after mapping \\
    $\mathbf{B}_{f}$ & $U\times U$ & diagonal write weights $\operatorname{diag}(\boldsymbol{\beta}_{f})$ \\
    $\boldsymbol{\alpha}_{f}$ & $d_{\mathrm{h}}$ & channel-wise retention of frame $f$ \\
    $\mathbf{S}_{b}$, $\mathbf{P}_{b}$ & $d_{\mathrm{h}}\times d_{\mathrm{h}}$ & aggregate key Gram and key-value matrices \\
    \bottomrule
  \end{tabularx}
\end{table}

\subsection{The Joint Write as a Maximum A Posteriori Estimate}
\label{sec:joint-derivation}
Before writing the outgoing frames, we apply their channel-wise retention to the incoming memory:
\[
\overline{\mathbf{M}}_{b}
=\operatorname{Diag}\!\left(\bigodot_{f\in\mathcal{W}_{b}}\boldsymbol{\alpha}_{f}\right)\mathbf{M}_{b},
\]
where the product is elementwise and $\operatorname{Diag}$ places the resulting vector on the diagonal. We use this retained memory as the mean of a Gaussian prior with identity precision for each value channel. Each frame contributes a linear observation with noise precision $\mathbf{B}_{f}$. With $\|\cdot\|_{\mathrm{F}}$ denoting the Frobenius norm, the posterior mean satisfies
\begin{equation}
\begin{aligned}
\mathbf{M}_{b+1}=\operatorname*{arg\,min}_{\mathbf{M}}\;\Bigl[
&\tfrac{1}{2}\bigl\|\mathbf{M}-\overline{\mathbf{M}}_{b}\bigr\|_{\mathrm{F}}^{2}\\
&+\tfrac{1}{2}\!\!\sum_{f\in\mathcal{W}_{b}}\!
\bigl\|\mathbf{B}_{f}^{1/2}(\widehat{\mathbf{K}}_{f}\mathbf{M}
-\widehat{\mathbf{V}}_{f})\bigr\|_{\mathrm{F}}^{2}\Bigr].
\end{aligned}
\label{eq:joint-objective-full}
\end{equation}
Setting the gradient with respect to $\mathbf{M}$ to zero gives:
\begin{equation}
\begin{aligned}
&\bigl(\mathbf{M}_{b+1}-\overline{\mathbf{M}}_{b}\bigr)\\
&\quad+\!\!\sum_{f\in\mathcal{W}_{b}}\!\!
\widehat{\mathbf{K}}_{f}^{\top}\mathbf{B}_{f}
\bigl(\widehat{\mathbf{K}}_{f}\mathbf{M}_{b+1}
-\widehat{\mathbf{V}}_{f}\bigr)=\mathbf{0},
\end{aligned}
\label{eq:joint-gradient}
\end{equation}
and hence the normal equations:
\begin{equation}
\bigl(\mathbf{I}_{d_{\mathrm{h}}}+\mathbf{S}_{b}\bigr)\mathbf{M}_{b+1}
=\overline{\mathbf{M}}_{b}+\mathbf{P}_{b},
\label{eq:joint-normal-full}
\end{equation}
where $\mathbf{I}_{d_{\mathrm{h}}}$ is the identity matrix. For each outgoing frame $f\in\mathcal{W}_{b}$, define
\[
\mathbf{S}_{f}=\widehat{\mathbf{K}}_{f}^{\top}\mathbf{B}_{f}\widehat{\mathbf{K}}_{f},
\qquad
\mathbf{P}_{f}=\widehat{\mathbf{K}}_{f}^{\top}\mathbf{B}_{f}\widehat{\mathbf{V}}_{f}.
\]
Summing these matrices over $f\in\mathcal{W}_{b}$ gives $\mathbf{S}_{b}$ and $\mathbf{P}_{b}$, respectively. The positive write weights make $\mathbf{S}_{b}$ positive semidefinite, so Eq.~\eqref{eq:joint-normal-full} has a unique solution. For $n=|\mathcal{W}_{b}|$ frames, forming the two sums costs $O(nU d_{\mathrm{h}}^{2})$ per head. The subsequent Cholesky solve costs $O(d_{\mathrm{h}}^{3})$ per head.

\subsection{Relation to Sequential Frame-Wise Writes}
\label{sec:sequential-relation}
Let $f_1,\ldots,f_n$ list the outgoing frames in write order. Under unit retention, the initial estimate is $\mathbf{M}^{(0)}=\overline{\mathbf{M}}_{b}=\mathbf{M}_{b}$. At step $j$, the sequential write carries forward the previous estimate as its prior mean and resets the prior precision to the identity. For $j=1,\ldots,n$, it computes
\begin{equation}
\mathbf{M}^{(j)}
=\bigl(\mathbf{I}_{d_{\mathrm{h}}}+\mathbf{S}_{f_j}\bigr)^{-1}
 \bigl(\mathbf{M}^{(j-1)}+\mathbf{P}_{f_j}\bigr).
\label{eq:sequential-resolvent}
\end{equation}
Each later write transforms the contributions of earlier frames, so changing the write order can change the final state $\mathbf{M}^{(n)}$. The joint write in Eq.~\eqref{eq:joint-normal-full} uses only the sums of the frame contributions, which are invariant to their accumulation order.

For a scalar example, take $S_1=S_2=1$, $P_1=1$, $P_2=0$, and an initial state of zero. Writing frame 1 first gives $1/2$ and then $1/4$. In reverse order the intermediate state is zero and the final state is $1/2$. The joint write gives $(1+0)/(1+1+1)=1/3$ in either order. Sec.~\ref{sec:frame-order-detail} evaluates this effect in the video model.

\subsection{Readout, Positional Encoding, and Cost}
\label{sec:readout-cost}
The readout is $\mathbf{R}_{b}=\widehat{\mathbf{Q}}_{b}\mathbf{M}_{b}/\sqrt{d_{\mathrm{h}}}$, and all tokens of a chunk read the same pre-update state.
The rotary encoding of $\widehat{\mathbf{K}}_{f}$ uses each frame's own temporal index, so the joint write removes the order dependence while preserving temporal position.
Per token, the readout costs $O(H d_{\mathrm{h}}^{2})$ multiply-adds independently of history length, compared with $O(H L_\text{ctx} d_{\mathrm{h}})$ for softmax attention over $L_\text{ctx}$ cached tokens.
The state occupies $12\times128\times128\times4$ bytes $=768$\,KiB per layer in FP32, i.e., about $11.3$\,MiB for 15 replaced layers and $17.3$\,MiB for 23, independent of video length.

\section{Training and Layer-Selection Details}
\label{sec:training-detail}

\begin{table*}[t]
\centering
\small
\caption{Training hyperparameters for Stages~1 and~3 of VHA conversion. Stage~3 settings apply to both VHA (50\%) and VHA (75\%) selected via DLS; Stage~2 (DLS) settings are detailed in Sec.~\ref{sec:layer-selection-config}.
}
\vspace{-0.7em}
\label{tab:training}
\begin{tabularx}{\textwidth}{>{\raggedright\arraybackslash}p{.16\textwidth}>{\raggedright\arraybackslash}X>{\raggedright\arraybackslash}X}
\toprule
\rowcolor{TableHeader}
\tblhead{Setting} & \tblhead{Stage 1} & \tblhead{Stage 3} \\
\midrule
Trainable scope & Independent per-layer candidates & Selected modules and low-rank adaptation (LoRA) parameters \\
Updates & 6000 per layer; 30 layers & 6000 per replacement budget \\
Data & 50,000 training and 1000 validation prompts & 3000 unique clean latents \\
Input & Gaussian noisy latents & Teacher-generated clean latents with scheduler noise \\
Sample shape & $[1,21,16,60,104]$ & Same as Stage 1 \\
Effective batch & 1 per layer; accumulation 1 & 2 distinct clean-latent samples per update \\
Objective & Attention-output mean squared error (MSE) & Velocity-prediction MSE over all 21 latent frames \\
Optimizer & AdamW & AdamW \\
Learning rate & $10^{-4}$ & $10^{-4}$ \\
Optimizer parameters & Moment coefficients $(0.9,0.95)$; numerical stabilizer $10^{-8}$ & Same as Stage 1 \\
Weight decay & 0.01; excluding designated decay parameters and timestep bias & 0.01; excluding decay parameters and timestep bias \\
Schedule & 100-step warmup, cosine decay & Same as Stage 1 \\
Gradient clipping & Maximum norm 1.0 & Maximum norm 1.0 after aggregation \\
Timestep sampling & 7 uniformly sampled scheduler indices, each repeated for 3 frames & 7 indices from the full scheduler, each repeated for 3 frames \\
Timestep shift & 8.0 & 5.0 \\
Random seed & Training/data: 20260810; initialization: 20260811 & 42 \\
Parameter precision & FP32 trainable master weights; BF16 teacher and forward & BF16 selected modules \\
Loss reduction & FP32 & FP32 \\
LoRA & None & Rank 16, scale 32; zero-initialized output factors \\
Saving / validation & Every 1000 steps; 32 validation batches & Save every 1000 steps \\
\bottomrule
\end{tabularx}
\end{table*}

\subsection{Baseline Attention Mechanisms}
\label{sec:baseline-adaptation}
The comparisons instantiate attention mechanisms in a common chunk-autoregressive backbone, retaining its unreplaced softmax layers, text-conditioning branch, and feed-forward networks.
These comparisons evaluate the adapted operators on this backbone. Table~\ref{tab:ablation-full} isolates the choice of joint versus sequential writes within \archname{} at the same replacement layers.
Queries can access preceding chunks and the entire current chunk, but not future chunks.
Bidirectional visibility within the current chunk therefore preserves the chunk-causal constraint.

\vspace{-1em}
\paragraph{\vdabaseline{}: Implicit Frame-wise Delta Updates.}
Video DeltaNet \cite{xi2026video} jointly handles correlated spatial writes within a frame through an implicit solve.
Our baseline likewise solves jointly within each frame and updates different frames in temporal order, using one scalar decay per frame and attention head.
Queries and keys use per-head feature maps, RoPE, and $\ell_{2}$ normalization.
The local window contains the current chunk and one preceding clean frame; a frame enters recurrent memory after leaving this window, avoiding duplicated local and memory context.
The state evolves forward in time without VDN-H3's reverse scan or boundary anchors.
A per-head gate modulates the memory readout before it is added to the local output and passed through a common output projection.
This adaptation does not retain the original model's linear-readout RMS normalization or separate branch output projections.
Its scalar decay and sequential frame-wise writes differ from the channel-wise decay and joint cross-frame writes in \archname{}.

\vspace{-1em}
\paragraph{\fgdnbaseline{}: Explicit Frame-wise Gated Delta Updates.}
FrameGDN \cite{zhu2026sanawm} adopts an explicit frame-level residual update, rather than an implicit solve.
Keys are $\ell_{2}$-normalized and divided by the square root of the number of spatial tokens per frame; feature maps and output gating follow the hybrid attention parameterization.
The write gate uses $2\operatorname{sigmoid}(\cdot)$ rather than the original $[0,1]$ parameterization, so the original gate-constrained stability result does not directly apply.
This configuration has no historical overlap in its local window.
All queries within a chunk first read the shared history, after which frames update the state sequentially.
It uses neither the original bidirectional scan nor the within-chunk reverse scan of the block-causal variant.

\vspace{-1em}
\paragraph{\hhbaseline{}: Feature-Map Linear Attention.}
This baseline uses the concatenated positive/negative softmax features of Hedgehog and the normalized linear-attention form adopted by LinVideo~\cite{zhang2024hedgehog,huang2026linvideo}.
We retain the backbone's Q/K/V and output projections, Q/K normalization, and three-dimensional RoPE, applying the positive feature map after RoPE.
Accumulated statistics cover all preceding chunks and the complete current chunk, excluding future chunks.
During streaming inference, noisy denoising calls leave committed history unchanged; the final clean call commits the current chunk.
No local softmax branch, decay gate, or delta update is added.
Layer selection and distillation follow our common pipeline rather than LinVideo's continuous-mixture selection, ADM, or subsequent DMD2 training.

\begin{table}[t]
  \centering
  \caption{VBench Visual Quality on short (81 frames) and long (321 frames) videos. For each video length, we rank all 20 hybrid scores across both replacement budgets and both selection methods (ARR and \selectname{}). Darker green with bold type marks first place; lighter green marks second. The full-attention teacher and the mean row are not ranked.
  }
  \vspace{-0.7em}
  \label{tab:quality-full}
  \small
  \renewcommand{\arraystretch}{1.1}
  \setlength{\tabcolsep}{4.6pt}
\begin{tabular}{lrrrr}
    \toprule
    & \multicolumn{4}{c}{\tblhead{Visual Quality $\uparrow$}}\\ \cmidrule(lr){2-5} & \multicolumn{2}{c}{\tblhead{Short}}& \multicolumn{2}{c}{\tblhead{Long}}\\
    \cmidrule(lr){2-3}\cmidrule(lr){4-5}
    \rowcolor{TableHeader}
 \tblhead{Model} & \tblhead{ARR} & \tblhead{{\selectname}} & \tblhead{ARR} & \tblhead{{\selectname}} \\
    \midrule
    Causal Forcing & \multicolumn{2}{c}{87.5216} & \multicolumn{2}{c}{86.8721} \\
    \midrule
    \tblours
    \mbox{{\archname} (50\%)} & 87.1837 & \tblbest{87.8282} & 86.0426 & \tblbest{86.6802} \\
    \tblours
    \mbox{{\archname} (75\%)} & 86.5200 & 87.2297 & 84.0073 & 85.0285 \\
    \addlinespace[2pt]
    \mbox{\vdabaseline{} (50\%)} & 86.5646 & \tblsecond{87.2459} & 85.2043 & 86.0060 \\
    \mbox{\vdabaseline{} (75\%)} & 86.1149 & 87.1388 & 84.9848 & 84.3626 \\
    \addlinespace[2pt]
    \mbox{ARL$^2$ (50\%)} & 86.7013 & 87.1546 & 85.1562 & \tblsecond{86.1155} \\
    \mbox{ARL$^2$ (75\%)} & 85.8730 & 86.2392 & 84.3213 & 84.6767 \\
    \addlinespace[2pt]
    \mbox{\fgdnbaseline{} (50\%)} & 86.7818 & 86.8430 & 84.5895 & 85.1648 \\
    \mbox{\fgdnbaseline{} (75\%)} & 86.5117 & 86.6680 & 83.4830 & 83.8641 \\
    \addlinespace[2pt]
    \mbox{\hhbaseline{} (50\%)} & 84.9320 & 85.2550 & 82.1797 & 82.2258 \\
    \mbox{\hhbaseline{} (75\%)} & 84.4235 & 84.5678 & 81.8355 & 81.6401 \\
    \midrule
    \rowcolor{TableGroup}
    \multicolumn{1}{l}{Mean over ten pairs} & 86.1607 & 86.6170 & 84.1804 & 84.5764 \\
    \bottomrule
  \end{tabular}
\end{table}

\vspace{-1em}
\paragraph{ARL$^{2}$: Scalar-Gated Cross-Frame Memory.} The original ARL$^2$ operator~\cite{li2026arl2} uses softmax attention within each frame and a fixed-size recurrent state across frames. In our adaptation, softmax attention spans the current three-frame chunk, and all its tokens query the same memory state from preceding chunks. A learned sigmoid gate scales the memory readout for each token and head before it is added to the local attention output. Only the final clean pass writes to memory: each head processes the chunk's tokens in sequence using a gated delta rule with scalar forget and write gates per token. By contrast, \archname{} jointly fits the frames that leave its local window.

\subsection{Three-Stage Conversion Details}
\label{sec:conversion-stages}
In Stage 1, we train each candidate attention module independently to match the output of the corresponding teacher attention layer. In Stage 2, we use \selectname{} to select the layers to replace (Sec.~\ref{sec:layer-selection-config}). In Stage 3, we jointly train the selected \archname{} modules and the LoRA adapters in those layers to match the teacher's velocity predictions.
Table~\ref{tab:training} lists the hyperparameters for \archname{}.
Stage 1 freezes the backbone and trains the decay and write projections, decay parameters, timestep biases, three feature-map projections, and output-gating projection.
Stage 3 additionally inserts LoRA into the attention q/k/v projections and the two feed-forward linear layers of each selected layer.
Each selected layer has 18 trainable tensors, giving 270 and 414 tensors for the two replacement budgets.

\subsection{Clean-Latent Generation}
The frozen teacher generates clean latents for 3000 fixed prompts, with text features of shape $[1,512,4096]$.
Generation uses four denoising timesteps, $[1000,750,500,250]$, a timestep shift of 5.0, and three latent frames per chunk, without a separate first frame.
Stage 3 samples training timesteps from the full scheduler and uses two distinct samples per update, for 12,000 sample uses over 6000 updates.
Each clean latent is used four times with two deterministic noise/timestep seed groups.
Seeds are derived using BLAKE2b from the sample index, reuse index, and stream name, with the reuse index taking values 0 or 1.

\begin{table}[t]
  \centering
  \caption{Visual Quality for \archname{} at 50\% replacement on the same prompts as Table~\ref{tab:quality-full}. Bold marks the highest score in each column. The last row disables the memory readout at inference while retaining state updates.}
  \vspace{-0.7em}
  \label{tab:ablation-full}
  \small
  \setlength{\tabcolsep}{5pt}
  \renewcommand{\arraystretch}{1.15}
  \begin{tabular}{@{}lrr@{}}
    \toprule
    \rowcolor{TableHeader}
    \tblhead{Variant} & \tblhead{Short $\uparrow$} & \tblhead{Long $\uparrow$} \\
    \midrule
    \tblours
    \archname{} (50\%) & \textbf{87.8282} & \textbf{86.6802} \\
    \midrule
    w/o temporal overlap & 87.4803 & 86.5224 \\
    w/ scalar decay & 87.1621 & 85.8544 \\
    w/ sequential updates & 87.4298 & 86.4010 \\
    \midrule
    w/o memory output & 87.0969 & 85.4381 \\
    \bottomrule
  \end{tabular}
\end{table}

\subsection{Layer-Selection Configuration}
\label{sec:layer-selection-config}
The \selectname{} searches used for the \archname{} quality-evaluation models run for 50 steps on 12 fixed prompts, using noisy latents with all 21 latent frames.
Each step uses three samples, giving 150 sample uses and 4,914,000 input tokens.
Search freezes the backbone and candidate modules and updates 30 FP32 layer scores.
AdamW uses moment coefficients $(0.9,0.95)$ and zero weight decay.
The learning rate warms up from $0.02/50$ to 0.02 over the first 20\% of the steps, remains constant for the middle 60\%, and decreases linearly to 0.002 over the final 20\%.
The surrogate temperature is $T=1$; the perturbation amplitude $\rho$ is 1 for the first 80\% of the steps and decreases to 0.1 over the last 20\%.
Every forward pass replaces exactly $K$ layers, where $K$ is the prescribed replacement budget.
The final set contains the top $K$ scores without exploration noise, breaking ties in favor of smaller layer indices.
Search validation uses fresh noise and timesteps for the same 12 prompts; the stability analysis in the main paper separately uses 32 development prompts with two samples each.
The calibration-size analysis uses the same 50-step configuration.

ARR evaluates the original model, 30 single-layer replacements, and 30 single-layer attention masks, generating $61\times12=732$ videos to rank layers by quality recovery.
ARR and \selectname{} produce separate replacement sets, each followed by Stage 3 distillation.

\begin{table*}[t]
  \centering
  \caption{Per-dimension VBench Visual Quality across attention architectures and selection strategies. The Mean column matches Table~\ref{tab:quality-full}.
  }
  \vspace{-0.7em}
  \label{tab:quality-perdim-short}
  \small
  \setlength{\tabcolsep}{10pt}
  \renewcommand{\arraystretch}{1.1}
  \begin{tabular}{lccccccc}
    \toprule
 \tblhead{Model} & \tblhead{Selection Strategy} & \tblhead{Subject} & \tblhead{Background} & \tblhead{Motion} & \tblhead{Aesthetic} & \tblhead{Imaging} & \tblhead{Mean} \\
    \midrule
    \tblours\multicolumn{8}{l}{\textit{\textbf{Short: 81 frames}}} \\
    Causal Forcing &  & 97.65 & 97.93 & 98.80 & 71.25 & 71.97 & 87.52 \\
    \midrule
    \multirow{2}{*}{\mbox{\archname{} (50\%)}} & ARR & 97.45 & 97.97 & 98.87 & 68.82 & 72.79 & 87.18 \\
     & DLS & 97.59 & 97.82 & 98.56 & 71.81 & 73.37 & 87.83 \\
    \addlinespace[1pt]
    \multirow{2}{*}{\mbox{\archname{} (75\%)}} & ARR & 96.95 & 97.46 & 98.71 & 67.72 & 71.76 & 86.52 \\
     & DLS & 97.31 & 97.84 & 98.54 & 69.66 & 72.80 & 87.23 \\
    \addlinespace[1pt]
    \multirow{2}{*}{\mbox{\vdabaseline{} (50\%)}} & ARR & 96.77 & 97.18 & 98.70 & 68.50 & 71.65 & 86.56 \\
     & DLS & 96.84 & 97.33 & 98.62 & 70.65 & 72.81 & 87.25 \\
    \addlinespace[1pt]
    \multirow{2}{*}{\mbox{\vdabaseline{} (75\%)}} & ARR & 96.82 & 97.57 & 98.58 & 67.88 & 69.70 & 86.11 \\
     & DLS & 97.17 & 97.69 & 98.51 & 69.98 & 72.35 & 87.14 \\
    \addlinespace[1pt]
    \multirow{2}{*}{\mbox{ARL$^2$ (50\%)}} & ARR & 96.20 & 97.20 & 98.39 & 69.92 & 71.79 & 86.70 \\
     & DLS & 96.33 & 97.08 & 98.21 & 71.42 & 72.71 & 87.15 \\
    \addlinespace[1pt]
    \multirow{2}{*}{\mbox{ARL$^2$ (75\%)}} & ARR & 95.60 & 96.70 & 98.42 & 67.22 & 71.41 & 85.87 \\
     & DLS & 95.30 & 96.27 & 98.52 & 68.65 & 72.46 & 86.24 \\
    \addlinespace[1pt]
    \multirow{2}{*}{\mbox{\fgdnbaseline{} (50\%)}} & ARR & 96.40 & 97.09 & 98.60 & 69.82 & 71.99 & 86.78 \\
     & DLS & 96.55 & 96.73 & 98.30 & 70.27 & 72.35 & 86.84 \\
    \addlinespace[1pt]
    \multirow{2}{*}{\mbox{\fgdnbaseline{} (75\%)}} & ARR & 96.30 & 97.00 & 98.44 & 69.04 & 71.77 & 86.51 \\
     & DLS & 95.98 & 96.87 & 98.36 & 70.03 & 72.11 & 86.67 \\
    \addlinespace[1pt]
    \multirow{2}{*}{\mbox{\hhbaseline{} (50\%)}} & ARR & 94.59 & 95.34 & 99.12 & 64.36 & 71.24 & 84.93 \\
     & DLS & 94.05 & 95.26 & 98.84 & 64.85 & 73.30 & 85.26 \\
    \addlinespace[1pt]
    \multirow{2}{*}{\mbox{\hhbaseline{} (75\%)}} & ARR & 92.30 & 96.26 & 99.33 & 64.14 & 70.07 & 84.42 \\
     & DLS & 91.95 & 95.98 & 99.11 & 64.63 & 71.18 & 84.57 \\
    \bottomrule
    \tblours\multicolumn{8}{l}{\textit{\textbf{Long: 321 frames}}} \\
    Causal Forcing &  & 98.63 & 97.23 & 98.71 & 66.69 & 73.09 & 86.87 \\
    \midrule
    \multirow{2}{*}{\mbox{\archname{} (50\%)}} & ARR & 98.63 & 97.15 & 98.71 & 62.58 & 73.13 & 86.04 \\
     & DLS & 98.24 & 96.68 & 98.44 & 65.43 & 74.61 & 86.68 \\
    \addlinespace[1pt]
    \multirow{2}{*}{\mbox{\archname{} (75\%)}} & ARR & 97.06 & 95.95 & 97.47 & 59.13 & 70.44 & 84.01 \\
     & DLS & 97.38 & 96.31 & 98.25 & 61.08 & 72.13 & 85.03 \\
    \addlinespace[1pt]
    \multirow{2}{*}{\mbox{\vdabaseline{} (50\%)}} & ARR & 97.90 & 96.64 & 98.60 & 61.08 & 71.78 & 85.20 \\
     & DLS & 98.23 & 96.73 & 98.82 & 63.77 & 72.50 & 86.01 \\
    \addlinespace[1pt]
    \multirow{2}{*}{\mbox{\vdabaseline{} (75\%)}} & ARR & 97.31 & 96.02 & 97.48 & 62.47 & 71.62 & 84.98 \\
     & DLS & 96.72 & 95.82 & 98.25 & 59.76 & 71.25 & 84.36 \\
    \addlinespace[1pt]
    \multirow{2}{*}{\mbox{ARL$^2$ (50\%)}} & ARR & 97.91 & 96.46 & 98.43 & 63.19 & 69.81 & 85.16 \\
     & DLS & 98.04 & 96.55 & 98.21 & 65.03 & 72.77 & 86.12 \\
    \addlinespace[1pt]
    \multirow{2}{*}{\mbox{ARL$^2$ (75\%)}} & ARR & 97.44 & 95.93 & 98.24 & 59.43 & 70.56 & 84.32 \\
     & DLS & 97.74 & 96.31 & 98.87 & 59.82 & 70.66 & 84.68 \\
    \addlinespace[1pt]
    \multirow{2}{*}{\mbox{\fgdnbaseline{} (50\%)}} & ARR & 97.39 & 96.05 & 98.28 & 61.29 & 69.94 & 84.59 \\
     & DLS & 97.56 & 96.31 & 98.35 & 62.56 & 71.02 & 85.16 \\
    \addlinespace[1pt]
    \multirow{2}{*}{\mbox{\fgdnbaseline{} (75\%)}} & ARR & 97.26 & 96.08 & 98.37 & 59.74 & 65.95 & 83.48 \\
     & DLS & 97.21 & 96.10 & 98.50 & 59.85 & 67.64 & 83.86 \\
    \addlinespace[1pt]
    \multirow{2}{*}{\mbox{\hhbaseline{} (50\%)}} & ARR & 97.20 & 96.32 & 98.96 & 57.07 & 61.35 & 82.18 \\
     & DLS & 96.28 & 95.81 & 99.03 & 57.23 & 62.80 & 82.23 \\
    \addlinespace[1pt]
    \multirow{2}{*}{\mbox{\hhbaseline{} (75\%)}} & ARR & 96.16 & 96.25 & 99.06 & 57.00 & 60.73 & 81.84 \\
     & DLS & 94.08 & 95.24 & 99.01 & 57.21 & 62.66 & 81.64 \\
    \bottomrule
  \end{tabular}
\end{table*}

\begin{table*}[t]
  \centering
  \caption{Effect of search budget on DLS (30 candidates, 15-layer budget, seed 42; validated on 32 prompts $\times$ 2 samples). ARR uses the same candidate pool and validation inputs. Jaccard similarity uses the 50-step DLS set. All selection times are measured end to end on the same server, from the start of the search through the selected layer set, and exclude the subsequent validation. The cost ratio at 50 DLS steps is $243.83/58.14=4.19$.
  }
  \vspace{-0.7em}
  \label{tab:search}
  \small
  \renewcommand{\arraystretch}{1.1}
  \setlength{\tabcolsep}{19pt}
  \begin{tabular}{lccccc}
    \toprule
    \rowcolor{TableHeader}
 \tblhead{Method} & \tblhead{Steps} & \tblhead{Search (min)} & \tblhead{Cost (min)} & \tblhead{Alignment error $\downarrow$} & \tblhead{Jaccard $\uparrow$} \\
    \midrule
    {\selectname} & 5   & 4.25   & 6.37   & 7.224081  & 0.875 \\
    {\selectname} & 10  & 8.08   & 10.21  & 7.500719  & 0.875 \\
    {\selectname} & 20  & 15.51  & 17.53  & 7.204626  & 1.000 \\
    {\selectname} & 25  & 36.63  & 38.73  & 7.204626  & 1.000 \\
    \rowcolor{TableOurs}
    {\selectname} & 50  & 56.05  & 58.14  & 7.204626  & 1.000 \\
    {\selectname} & 100 & 94.41  & 96.51  & 7.204626  & 1.000 \\
    {\selectname} & 150 & 123.06 & 125.12 & 7.204626  & 1.000 \\
    {\selectname} & 200 & 148.95 & 151.30 & 7.204626  & 1.000 \\
    {\selectname} & 250 & 157.88 & 159.93 & 7.204626  & 1.000 \\
    \midrule
    ARR          & -- & --    & 243.83 & 20.197690 & 0.304 \\
    \bottomrule
  \end{tabular}
\end{table*}

\begin{table*}[t]
  \centering
  \caption{Effect of calibration content on DLS (12 disjoint prompts per group). Cells report alignment error / Jaccard similarity to each group's own 250-step layer set, the longest run used as the stability anchor. All four groups select the same layer set at 50 and 100 steps.
  }
  \vspace{-0.7em}
  \label{tab:prompt-content}
  \small
  \renewcommand{\arraystretch}{1.1}
  \setlength{\tabcolsep}{17pt}
  \begin{tabular}{lcccc}
    \toprule
    \rowcolor{TableHeader}
 \tblhead{Prompt group} & \tblhead{20 steps} & \tblhead{50 steps} & \tblhead{100 steps} & \tblhead{250 steps} \\
    \midrule
    \rowcolor{TableOurs}
    Original & 7.204626 / 1.0000 & 7.204626 / 1.0000 & 7.204626 / 1.0000 & 7.204626 / 1.0000 \\
    Group A & 7.204626 / 0.8750 & 7.204626 / 0.8750 & 7.204626 / 0.8750 & 7.205991 / 1.0000 \\
    Group B & 7.547296 / 0.7647 & 7.204626 / 1.0000 & 7.204626 / 1.0000 & 7.204626 / 1.0000 \\
    Group C & 7.500719 / 0.8750 & 7.204626 / 1.0000 & 7.204626 / 1.0000 & 7.204626 / 1.0000 \\
    \bottomrule
  \end{tabular}
\end{table*}

\begin{table*}[!ht]
  \centering
  \caption{Effect of calibration set size on DLS at 50 steps (3 samples/step, 150 total sample uses) using nested prompt subsets. All runs share the same candidate pool, 15-layer budget, seed 42, and validation set, yielding identical layer sets (Jaccard reference). Prompt reuse varies because total sample uses are fixed.
  }
  \vspace{-0.7em}
  \label{tab:prompt-count}
  \small
  \renewcommand{\arraystretch}{1.1}
  \setlength{\tabcolsep}{23pt}
  \begin{tabular}{ccccc}
    \toprule
    \rowcolor{TableHeader}
 \tblhead{Prompts} & \tblhead{Uses per prompt} & \tblhead{Alignment error $\downarrow$} & \tblhead{Jaccard $\uparrow$} & \tblhead{Full coverage} \\
    \midrule
    4  & 37--38 & 7.204626 & 1.000 & Yes \\
    8  & 18--19 & 7.204626 & 1.000 & Yes \\
    16 & 9--10  & 7.204626 & 1.000 & Yes \\
    32 & 4--5   & 7.204626 & 1.000 & Yes \\
    64 & 2--3   & 7.204626 & 1.000 & Yes \\
    \bottomrule
  \end{tabular}
\end{table*}

\subsection{Selected Layer Indices}
The \archname{} replacement sets are listed below using zero-based indices.
\begin{description}
\item[\archname{} (50\%), \selectname{}:] 0, 12, 14, 16, 17, 19, 20, 21, 23, 24, 25, 26, 27, 28, 29.
\item[\archname{} (75\%), \selectname{}:] 0, 1, 5, 8, 9, 10, 12, 13, 14, 15, 16, 17, 19, 20, 21, 22, 23, 24, 25, 26, 27, 28, 29.
\item[\archname{} (50\%), ARR:] 1, 4, 8, 9, 10, 11, 12, 14, 16, 18, 19, 20, 21, 22, 29.
\item[\archname{} (75\%), ARR:] 1, 2, 3, 4, 5, 8, 9, 10, 11, 12, 13, 14, 15, 16, 18, 19, 20, 21, 22, 24, 25, 28, 29.
\end{description}

\section{Full Quality, Ablation, and Frame-Order Results}
\label{sec:quality-detail}
Table~\ref{tab:quality-full} retains four decimal places and the paired means underlying the main quality table.

\vspace{-1em}
\paragraph{Benchmark and Metrics.}
Visual Quality is measured with VBench~\citep{huang2024vbench} on short videos (81 frames) and with VBench-Long~\citep{huang2025vbenchpp} on long videos (321 frames).
Both suites report five dimensions: subject consistency, background consistency, motion smoothness, aesthetic quality and imaging quality.
The five normalized dimensions are combined with equal weights and reported in percent.
All configurations are evaluated on the same prompts, drawn at random from the VBench prompt pool. The five-dimension means describe these prompts at 81 and 321 frames. The 921-frame experiments in Sec.~\ref{sec:full-efficiency} measure inference efficiency.

\vspace{-1em}
\paragraph{Qualitative Frame Sampling.}
The qualitative comparison in the main context presents six representative qualitative comparisons pairing the full-attention Causal Forcing reference and \archname{} against \textsc{ARL}$^2$, \vdabaseline{}, and \fgdnbaseline{} (two cases each), with all hybrid configurations using the same backbone and a 50\% \selectname{} budget.
Frames are sampled at synchronized indices ($\#0$, $\#160$, and $\#320$, corresponding to 0, 10, and 20\,s at 16\,fps), enabling direct frame-matched inspection of subject consistency and local detail.

\subsection{Per-Dimension Quality}
\label{sec:perdim}
Table~\ref{tab:quality-perdim-short} reports the five component scores. With \selectname{}, \archname{} at 50\% replacement scores 87.83 on Short and 86.68 on Long, compared with 87.52 and 86.87 for the teacher. At 75\% replacement the corresponding means are 87.23 and 85.03.

\subsection{Complete Structural Ablations}
\label{sec:ablation-detail}
Table~\ref{tab:ablation-full} reports the five-dimension means for the same prompts. Joint writes exceed sequential writes by 0.40 points on Short and 0.28 on Long.
Each trained variant independently completes Stage 1, Stage 2 (\selectname{} at a 50\% budget), and Stage 3, selecting the same 15 layers.
The memory-output intervention uses the full model's weights and zeros the gated memory readout while retaining state updates and branch computation.

\subsection{Frame-Order Permutation Analysis}
\label{sec:frame-order-detail}
We use the frozen 6000-update checkpoints of \archname{} (50\%) and its trained sequential-update ablation, which replace the same 15 layers.
For each model, 32 fixed prompts produce normal trajectories of 81 latent frames (27 chunks) at $832\times480$, using the four-step generation schedule above.
Prompts are sampled before observing permutation results from the 946-entry VBench prompt source, excluding exact text matches to the 300-prompt quality pool and the available \selectname{} search/validation manifests.
These exclusions do not establish absence from all training data.
We observe the second, twelfth, and twenty-fourth clean-write commits at every replaced layer.
With one-frame temporal overlap, each observed group comprises the preceding chunk's last frame and the current chunk's first two frames, rather than all three frames of the current chunk.

\vspace{-1em}
\paragraph{Paired Write Interventions.}
Every permutation begins from the identical unperturbed pre-update state of its own model.
The processing-order intervention reorders the captured per-frame retention vectors, Gram matrices, and key-value write matrices as complete bundles; each frame retains its original positional encoding.
The temporal-position intervention instead moves pre-RoPE key features, value features, and content-dependent gates to the group's fixed chronological slots, then reapplies memory RoPE and reconstructs the write statistics.
This isolates content-position assignment at the memory write; upstream hidden representations are not regenerated under a reordered video.
Counterfactual states never replace the normal memory or local-attention caches.

\vspace{-1em}
\paragraph{Readout and Aggregation.}
Let $b$ index chunks from zero and $h\in\{1,\ldots,H\}$ index the $H$ attention heads, each of width $d_{\mathrm{h}}$.
For permutation $\pi$ of the write group, let $\mathbf{M}_{b+1,h}^{(\pi)}$ be the resulting per-head memory state; $\mathrm{id}$ denotes the identity permutation.
Holding the next chunk's mapped-query matrix $\widehat{\mathbf{Q}}_{b+1,h}$ fixed at its first denoising step, we concatenate per-head readouts into $\mathbf{R}_{b+1}^{(\pi)}$ and measure its relative change $\delta_{\mathrm{R}}(\pi)$:
\begin{equation}
\begin{aligned}
\mathbf{R}_{b+1,h}^{(\pi)}
  &=\widehat{\mathbf{Q}}_{b+1,h}\mathbf{M}_{b+1,h}^{(\pi)}/\sqrt{d_{\mathrm{h}}},\\
\mathbf{R}_{b+1}^{(\pi)}
  &=\operatorname{Concat}_{h=1}^{H}\!\left(\mathbf{R}_{b+1,h}^{(\pi)}\right),\\
\delta_{\mathrm{R}}(\pi)
  &=\frac{\|\mathbf{R}_{b+1}^{(\pi)}-\mathbf{R}_{b+1}^{(\mathrm{id})}\|_{\mathrm{F}}}
  {\operatorname{max}(\|\mathbf{R}_{b+1}^{(\mathrm{id})}\|_{\mathrm{F}},10^{-30})}.
\end{aligned}
\end{equation}
Here $\operatorname{Concat}$ concatenates value channels across heads, and $\|\cdot\|_{\mathrm{F}}$ is the Frobenius norm over the resulting token-by-channel matrix before output gating.
For each prompt, we average $\delta_{\mathrm{R}}$ over the five nonidentity permutations, 15 layers, and three observed commits, then average these prompt-level values across the 32 prompts.
The main figure reports $100\delta_{\mathrm{R}}$ using native FP32 updates and BF16 readout, showing all 32 prompt-level values per model and intervention.
Its error bars are 95\% percentile bootstrap confidence intervals for the mean, obtained by resampling the 32 prompt-level summaries 10,000 times.
These intervals describe variation across prompts for the fixed checkpoints, not variation across training runs.
The two models use their own unperturbed trajectories; raw states are not compared across separately trained checkpoints.

\vspace{-1em}
\paragraph{Numerical Controls.}
For both models, a three-chunk preflight produces bitwise-identical latent outputs with and without observation hooks.
Native identity updates and repeated replays agree exactly, and identity readout differences are zero throughout the collected trajectories.
An FP64 diagnostic recomputes the solve and readout from the captured FP32 sufficient statistics, rather than rerunning the full model in FP64.
In this diagnostic, processing-order changes are 0\% for joint updates and 14.0731\% for sequential updates; temporal-position changes are 19.5251\% and 13.7160\%, respectively.
The disappearance of the small native joint-update difference supports a numerical-rounding explanation, while the temporal-position response persists.

\section{Additional Analysis of \selectname{}}
\label{sec:das-detail}

\paragraph{Representation Error and Layer Sets.}
We fix the pool of 30 candidate modules, the budget of 15 replaced layers, and random seed 42.
These controlled search conditions are not multi-seed replications.
We evaluate each selected layer set on frozen representations before Stage~3 distillation.
Table~\ref{tab:search} lists checkpoints with the original calibration set and the fixed ARR layer set; Tables~\ref{tab:prompt-content} and~\ref{tab:prompt-count} vary calibration content and the number of distinct prompts.
Identical layer sets, frozen weights, and validation inputs produce the same deterministic error, so repeated equal values do not constitute independent replications.

\begin{samepage}
For a selected layer set $\mathcal{S}$ and reference set $\mathcal{S}_{\mathrm{ref}}$, define their Jaccard index using set cardinality $|\cdot|$:
\begin{equation}
\operatorname{Jaccard}(\mathcal{S},\mathcal{S}_{\mathrm{ref}})
=\frac{|\mathcal{S}\cap\mathcal{S}_{\mathrm{ref}}|}{|\mathcal{S}\cup\mathcal{S}_{\mathrm{ref}}|}.
\end{equation}
\end{samepage}
The search-budget table uses the 50-step set as its reference; the content table uses each group's own 250-step set, the longest run; the prompt-count table uses the common set selected by all five sizes.
All four calibration groups selected the same 15 layers at 50 and 100 steps. At 250 steps, Group A exchanged one layer, retaining 14 of the 15 and changing its alignment error from 7.204626 to 7.205991.

\vspace{-1em}
\paragraph{Selection Cost.}
Both procedures are timed end to end on the same server, from the first step of the search through the selected layer set, and the reported times exclude the subsequent validation.
On the original calibration set, 50 and 250 \selectname{} steps select the same 15 layers, so the 50-step setting used for the quality models keeps the same layer sets and costs 58.14 minutes instead of 159.93 (Table~\ref{tab:search}).
ARR requires generating and scoring 732 videos and takes 243.83 minutes under the same protocol.
\selectname{} selects layers directly from teacher and student representations.

\section{Efficiency and Implementation Details}
\label{sec:full-efficiency}
The following tables report all 55 configuration-length measurements, including denoising, decoding, total latency, throughput, latency ratios relative to CF, and memory use.

\vspace{-1em}
\paragraph{Timing and Aggregation.}
For all configurations, generation latency runs from the first denoising step through VAE decoding, excluding warmup, weight loading, and text encoding.
Every configuration is measured with the same prompt, seed 42, and the same four-GPU setup, and latency and throughput are averaged over its timed runs.
Speedup divides the teacher's mean latency by the configuration's mean latency at the same length.
Peak memory sums the four per-device peaks, which can occur at different times.

\subsection{State and Memory Accounting}
\label{sec:state-budget}
Table~\ref{tab:state-budget} gives the recurrent-state size. At 921 frames and nominal 75\% replacement, \archname{} takes 268.115\,s versus 573.496\,s for Causal Forcing ($2.14\times$ observed speedup). The sum of per-GPU peak memory drops from 89.443 to 43.225\,GiB (51.7\%).
\begin{table}[!h]
  \centering
  \caption{Analytic recurrent-state budget of \archname{}. The state size depends only on width and replacement budget, not on video length; the last row is the measured end-to-end effect at 921 frames.}
  \vspace{-0.7em}
  \label{tab:state-budget}
  \small
  \renewcommand{\arraystretch}{1.1}
  \setlength{\tabcolsep}{2.5pt}
  \begin{tabular}{lcc}
    \toprule
    \rowcolor{TableHeader}
 \tblhead{Item} & \tblhead{Value} & \tblhead{Note} \\
    \midrule
    Per-layer state & 768\,KiB & $12\times128\times128\times$FP32 \\
    15 replaced layers & 11.3\,MiB & independent of length \\
    23 replaced layers & 17.3\,MiB & independent of length \\
    Peak memory at 921 frames & $-51.7\%$ & vs.\ Causal Forcing \\
    \bottomrule
  \end{tabular}
\end{table}

\begin{table*}[!t]
\centering
\footnotesize
\setlength{\tabcolsep}{3pt}
\renewcommand{\arraystretch}{1.15}
\caption{Inference efficiency at 81 frames under DLS selection. Latency is in seconds, throughput in frames/s, and memory in GiB (definitions and aggregation in Sec.~\ref{sec:full-efficiency}). Peak sum adds the independent peak memory of four GPUs rather than their simultaneous aggregate peak.
}
\vspace{-0.7em}
\label{tab:efficiency-full}
\begin{tabular}{rlrrrrrr}
\toprule
    \rowcolor{TableHeader}
 \tblhead{Frames} & \tblhead{Configuration} & \tblhead{Denoising} & \tblhead{Decoding} & \tblhead{Total} & \tblhead{FPS} & \tblhead{Speedup} & \tblhead{Peak sum} \\
\midrule
81 & Causal Forcing & 9.422 & 9.127 & 18.549 & 4.367 & 1.000$\times$ & 31.125 \\
    \tblours
81 & \mbox{{\archname} (50\%)} & 7.415 & 9.033 & 16.447 & 4.925 & 1.128$\times$ & 29.390 \\
    \tblours
81 & \mbox{{\archname} (75\%)} & 7.336 & 9.020 & 16.356 & 4.952 & 1.134$\times$ & 28.032 \\
\addlinespace[2pt]
81 & \mbox{\vdabaseline{} (50\%)} & 9.911 & 9.086 & 18.997 & 4.264 & 0.976$\times$ & 28.926 \\
81 & \mbox{\vdabaseline{} (75\%)} & 10.252 & 9.078 & 19.331 & 4.190 & 0.960$\times$ & 27.534 \\
\addlinespace[2pt]
81 & \mbox{ARL$^2$ (50\%)} & 10.121 & 9.129 & 19.250 & 4.208 & 0.964$\times$ & 28.642 \\
81 & \mbox{ARL$^2$ (75\%)} & 10.568 & 9.130 & 19.698 & 4.112 & 0.942$\times$ & 27.168 \\
\addlinespace[2pt]
81 & \mbox{\fgdnbaseline{} (50\%)} & 9.461 & 9.129 & 18.590 & 4.357 & 0.998$\times$ & 28.642 \\
81 & \mbox{\fgdnbaseline{} (75\%)} & 9.525 & 9.129 & 18.654 & 4.342 & 0.994$\times$ & 27.168 \\
\addlinespace[2pt]
81 & \mbox{\hhbaseline{} (50\%)} & 8.735 & 9.125 & 17.860 & 4.535 & 1.039$\times$ & 28.502 \\
81 & \mbox{\hhbaseline{} (75\%)} & 8.388 & 9.129 & 17.517 & 4.624 & 1.059$\times$ & 27.022 \\
\bottomrule
\end{tabular}
\end{table*}

\begin{table*}[!t]
\centering
\footnotesize
\setlength{\tabcolsep}{3pt}
\renewcommand{\arraystretch}{1.15}
\caption{Efficiency at 165 frames. Units and aggregation follow Table~\ref{tab:efficiency-full}.}
\vspace{-0.7em}
\label{tab:efficiency-full-165}
\begin{tabular}{rlrrrrrr}
\toprule
    \rowcolor{TableHeader}
 \tblhead{Frames} & \tblhead{Configuration} & \tblhead{Denoising} & \tblhead{Decoding} & \tblhead{Total} & \tblhead{FPS} & \tblhead{Speedup} & \tblhead{Peak sum} \\
\midrule
165 & Causal Forcing & 25.093 & 18.492 & 43.585 & 3.786 & 1.000$\times$ & 36.954 \\
    \tblours
165 & \mbox{{\archname} (50\%)} & 18.082 & 18.271 & 36.352 & 4.539 & 1.199$\times$ & 32.405 \\
    \tblours
165 & \mbox{{\archname} (75\%)} & 16.087 & 18.385 & 34.472 & 4.787 & 1.264$\times$ & 29.548 \\
\addlinespace[2pt]
165 & \mbox{\vdabaseline{} (50\%)} & 22.959 & 18.430 & 41.389 & 3.987 & 1.053$\times$ & 31.944 \\
165 & \mbox{\vdabaseline{} (75\%)} & 21.836 & 18.418 & 40.255 & 4.099 & 1.083$\times$ & 29.051 \\
\addlinespace[2pt]
165 & \mbox{ARL$^2$ (50\%)} & 23.293 & 18.491 & 41.784 & 3.949 & 1.043$\times$ & 31.660 \\
165 & \mbox{ARL$^2$ (75\%)} & 22.501 & 18.494 & 40.995 & 4.025 & 1.063$\times$ & 28.685 \\
\addlinespace[2pt]
165 & \mbox{\fgdnbaseline{} (50\%)} & 22.015 & 18.494 & 40.508 & 4.073 & 1.076$\times$ & 31.660 \\
165 & \mbox{\fgdnbaseline{} (75\%)} & 20.399 & 18.491 & 38.890 & 4.243 & 1.121$\times$ & 28.685 \\
\addlinespace[2pt]
165 & \mbox{\hhbaseline{} (50\%)} & 20.506 & 18.484 & 38.990 & 4.232 & 1.118$\times$ & 31.520 \\
165 & \mbox{\hhbaseline{} (75\%)} & 18.062 & 18.497 & 36.559 & 4.513 & 1.192$\times$ & 28.539 \\
\bottomrule
\end{tabular}
\end{table*}

\begin{table*}[!t]
\centering
\footnotesize
\setlength{\tabcolsep}{3pt}
\renewcommand{\arraystretch}{1.15}
\caption{Efficiency at 321 frames. Units and aggregation follow Table~\ref{tab:efficiency-full}.}
\vspace{-0.7em}
\label{tab:efficiency-full-321}
\begin{tabular}{rlrrrrrr}
\toprule
    \rowcolor{TableHeader}
 \tblhead{Frames} & \tblhead{Configuration} & \tblhead{Denoising} & \tblhead{Decoding} & \tblhead{Total} & \tblhead{FPS} & \tblhead{Speedup} & \tblhead{Peak sum} \\
\midrule
321 & Causal Forcing & 71.965 & 35.949 & 107.913 & 2.975 & 1.000$\times$ & 47.781 \\
    \tblours
321 & \mbox{{\archname} (50\%)} & 46.731 & 35.554 & 82.285 & 3.901 & 1.311$\times$ & 38.014 \\
    \tblours
321 & \mbox{{\archname} (75\%)} & 36.079 & 35.748 & 71.827 & 4.469 & 1.502$\times$ & 32.371 \\
\addlinespace[2pt]
321 & \mbox{\vdabaseline{} (50\%)} & 56.069 & 35.760 & 91.829 & 3.496 & 1.175$\times$ & 37.550 \\
321 & \mbox{\vdabaseline{} (75\%)} & 47.731 & 35.577 & 83.309 & 3.853 & 1.295$\times$ & 31.874 \\
\addlinespace[2pt]
321 & \mbox{ARL$^2$ (50\%)} & 56.649 & 35.876 & 92.525 & 3.469 & 1.166$\times$ & 37.266 \\
321 & \mbox{ARL$^2$ (75\%)} & 48.963 & 35.678 & 84.641 & 3.793 & 1.275$\times$ & 31.509 \\
\addlinespace[2pt]
321 & \mbox{\fgdnbaseline{} (50\%)} & 54.059 & 35.890 & 89.950 & 3.569 & 1.200$\times$ & 37.266 \\
321 & \mbox{\fgdnbaseline{} (75\%)} & 44.954 & 35.717 & 80.671 & 3.979 & 1.338$\times$ & 31.508 \\
\addlinespace[2pt]
321 & \mbox{\hhbaseline{} (50\%)} & 51.310 & 35.901 & 87.212 & 3.681 & 1.237$\times$ & 37.127 \\
321 & \mbox{\hhbaseline{} (75\%)} & 40.321 & 35.723 & 76.044 & 4.221 & 1.419$\times$ & 31.362 \\
\bottomrule
\end{tabular}
\end{table*}

\begin{table*}[!t]
\centering
\footnotesize
\setlength{\tabcolsep}{3pt}
\renewcommand{\arraystretch}{1.15}
\caption{Efficiency at 501 frames. Units and aggregation follow Table~\ref{tab:efficiency-full}.}
\vspace{-0.7em}
\label{tab:efficiency-full-501}
\begin{tabular}{rlrrrrrr}
\toprule
    \rowcolor{TableHeader}
 \tblhead{Frames} & \tblhead{Configuration} & \tblhead{Denoising} & \tblhead{Decoding} & \tblhead{Total} & \tblhead{FPS} & \tblhead{Speedup} & \tblhead{Peak sum} \\
\midrule
501 & Causal Forcing & 154.912 & 55.976 & 210.888 & 2.376 & 1.000$\times$ & 60.283 \\
    \tblours
501 & \mbox{{\archname} (50\%)} & 93.805 & 55.797 & 149.601 & 3.349 & 1.410$\times$ & 44.487 \\
    \tblours
501 & \mbox{{\archname} (75\%)} & 66.796 & 55.529 & 122.325 & 4.096 & 1.724$\times$ & 35.628 \\
\addlinespace[2pt]
501 & \mbox{\vdabaseline{} (50\%)} & 108.678 & 55.875 & 164.553 & 3.045 & 1.282$\times$ & 44.023 \\
501 & \mbox{\vdabaseline{} (75\%)} & 84.166 & 55.864 & 140.030 & 3.578 & 1.506$\times$ & 35.130 \\
\addlinespace[2pt]
501 & \mbox{ARL$^2$ (50\%)} & 109.660 & 56.000 & 165.660 & 3.024 & 1.273$\times$ & 43.739 \\
501 & \mbox{ARL$^2$ (75\%)} & 85.857 & 55.997 & 141.855 & 3.532 & 1.487$\times$ & 34.764 \\
\addlinespace[2pt]
501 & \mbox{\fgdnbaseline{} (50\%)} & 105.728 & 56.032 & 161.760 & 3.097 & 1.304$\times$ & 43.739 \\
501 & \mbox{\fgdnbaseline{} (75\%)} & 79.694 & 56.000 & 135.695 & 3.692 & 1.554$\times$ & 34.764 \\
\addlinespace[2pt]
501 & \mbox{\hhbaseline{} (50\%)} & 101.233 & 55.975 & 157.208 & 3.187 & 1.341$\times$ & 43.599 \\
501 & \mbox{\hhbaseline{} (75\%)} & 72.432 & 56.036 & 128.468 & 3.900 & 1.642$\times$ & 34.618 \\
\bottomrule
\end{tabular}
\end{table*}

\begin{table*}[!t]
\centering
\footnotesize
\setlength{\tabcolsep}{3pt}
\renewcommand{\arraystretch}{1.15}
\caption{Efficiency at 921 frames. Units and aggregation follow Table~\ref{tab:efficiency-full}.}
\vspace{-0.7em}
\label{tab:efficiency-full-921}
\begin{tabular}{rlrrrrrr}
\toprule
    \rowcolor{TableHeader}
 \tblhead{Frames} & \tblhead{Configuration} & \tblhead{Denoising} & \tblhead{Decoding} & \tblhead{Total} & \tblhead{FPS} & \tblhead{Speedup} & \tblhead{Peak sum} \\
\midrule
921 & Causal Forcing & 470.347 & 103.149 & 573.496 & 1.606 & 1.000$\times$ & 89.443 \\
    \tblours
921 & \mbox{{\archname} (50\%)} & 268.056 & 102.448 & 370.503 & 2.486 & 1.548$\times$ & 59.584 \\
    \tblours
921 & \mbox{{\archname} (75\%)} & 165.236 & 102.879 & 268.115 & 3.435 & 2.139$\times$ & 43.225 \\
\addlinespace[2pt]
921 & \mbox{\vdabaseline{} (50\%)} & 292.760 & 102.804 & 395.564 & 2.328 & 1.450$\times$ & 59.120 \\
921 & \mbox{\vdabaseline{} (75\%)} & 198.193 & 102.923 & 301.117 & 3.059 & 1.905$\times$ & 42.727 \\
\addlinespace[2pt]
921 & \mbox{ARL$^2$ (50\%)} & 294.542 & 103.460 & 398.003 & 2.314 & 1.441$\times$ & 58.836 \\
921 & \mbox{ARL$^2$ (75\%)} & 201.210 & 103.500 & 304.710 & 3.023 & 1.882$\times$ & 42.362 \\
\addlinespace[2pt]
921 & \mbox{\fgdnbaseline{} (50\%)} & 287.108 & 103.132 & 390.240 & 2.360 & 1.470$\times$ & 58.836 \\
921 & \mbox{\fgdnbaseline{} (75\%)} & 189.811 & 103.349 & 293.161 & 3.142 & 1.956$\times$ & 42.362 \\
\addlinespace[2pt]
921 & \mbox{\hhbaseline{} (50\%)} & 278.894 & 103.234 & 382.128 & 2.410 & 1.501$\times$ & 58.696 \\
921 & \mbox{\hhbaseline{} (75\%)} & 176.139 & 103.292 & 279.430 & 3.296 & 2.052$\times$ & 42.214 \\
\bottomrule
\end{tabular}
\end{table*}
\section{Complete Qualitative Comparisons}
\label{sec:qualitative-full}
This section collects the 24 cases used for qualitative inspection: 12 VBench prompts and 12 real-world prompts.
For every case the six rows show the same methods at identical frame indices ($0/80/160/240/320$, i.e., $0/5/10/15/20$\,s at 16\,fps), so the rows differ only in the generated content and not in which moment of the video is displayed.
Each hybrid model replaces 50\% of the layers using its own selected set. The Causal Forcing teacher retains full attention in all layers. The VHA row is outlined.
The VBench cases were originally prepared with asynchronous frame selection and are re-assembled here from the saved synchronized frames, so both groups follow the same protocol.
Cases are shown in a fixed order and were not selected per method; these pages are qualitative evidence, not a benchmark sample.

\makeatletter
\setlength{\@dblfptop}{0pt plus 1fil}
\setlength{\@dblfpsep}{10pt}
\setlength{\@dblfpbot}{0pt plus 1fil}
\makeatother

\begin{figure*}[p]
  \centering
  \begin{minipage}{0.9\textwidth}
    \centering
    \includegraphics[width=\linewidth]{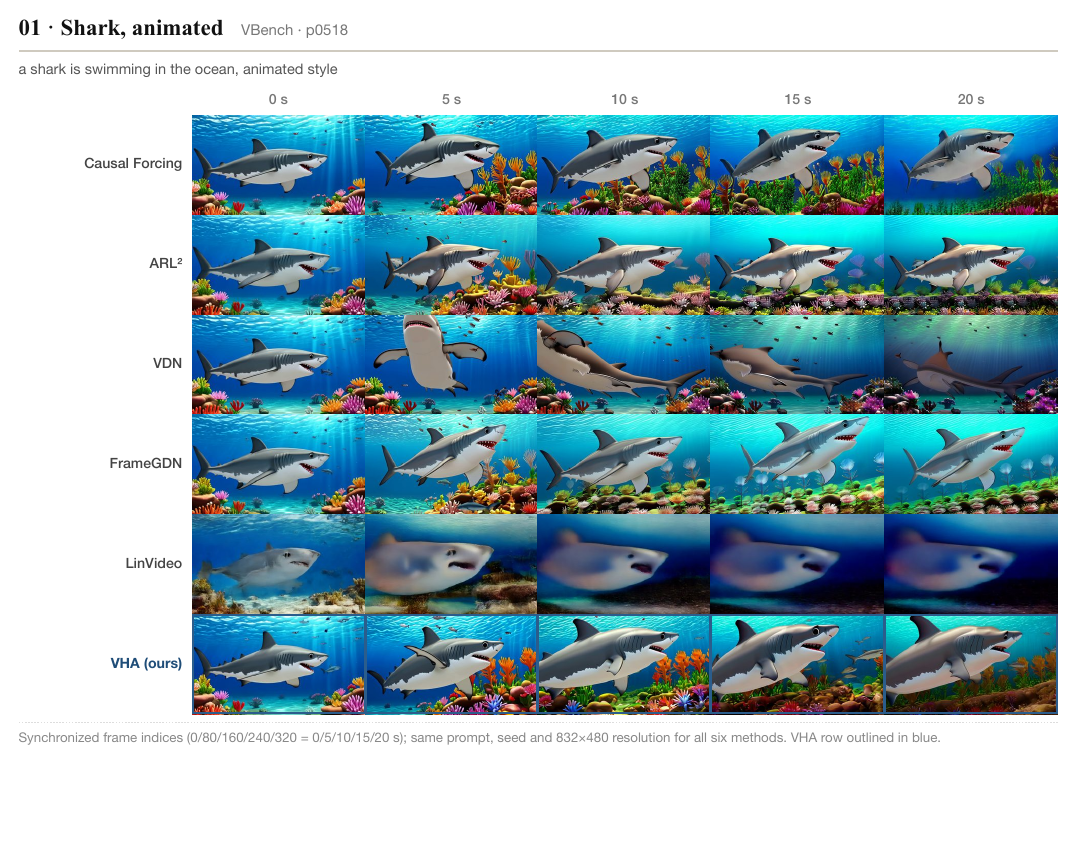}
    \\
    \vspace{-5em}
  \end{minipage}\par\vspace{8pt}
  \begin{minipage}{0.9\textwidth}
    \centering
    \includegraphics[width=\linewidth]{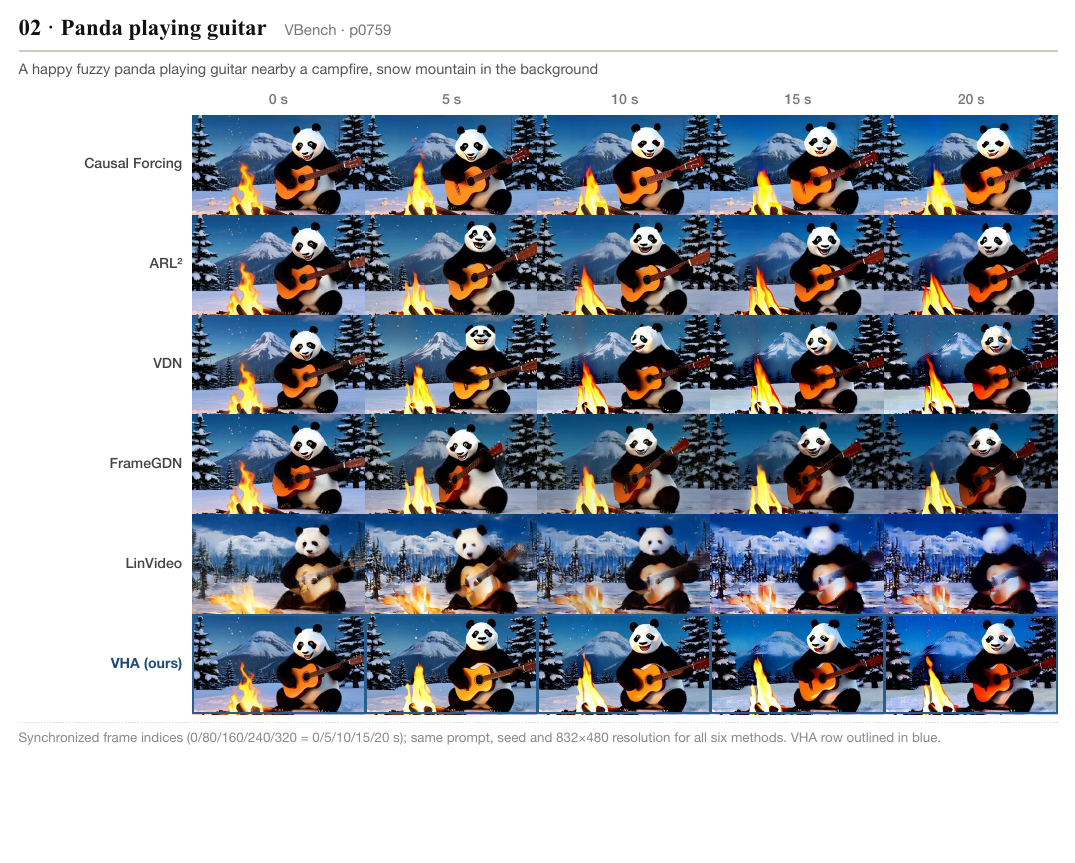}
    \\
    \vspace{-5em}
  \end{minipage}
\end{figure*}

\begin{figure*}[p]
  \centering
  \begin{minipage}{0.9\textwidth}
    \centering
    \includegraphics[width=\linewidth]{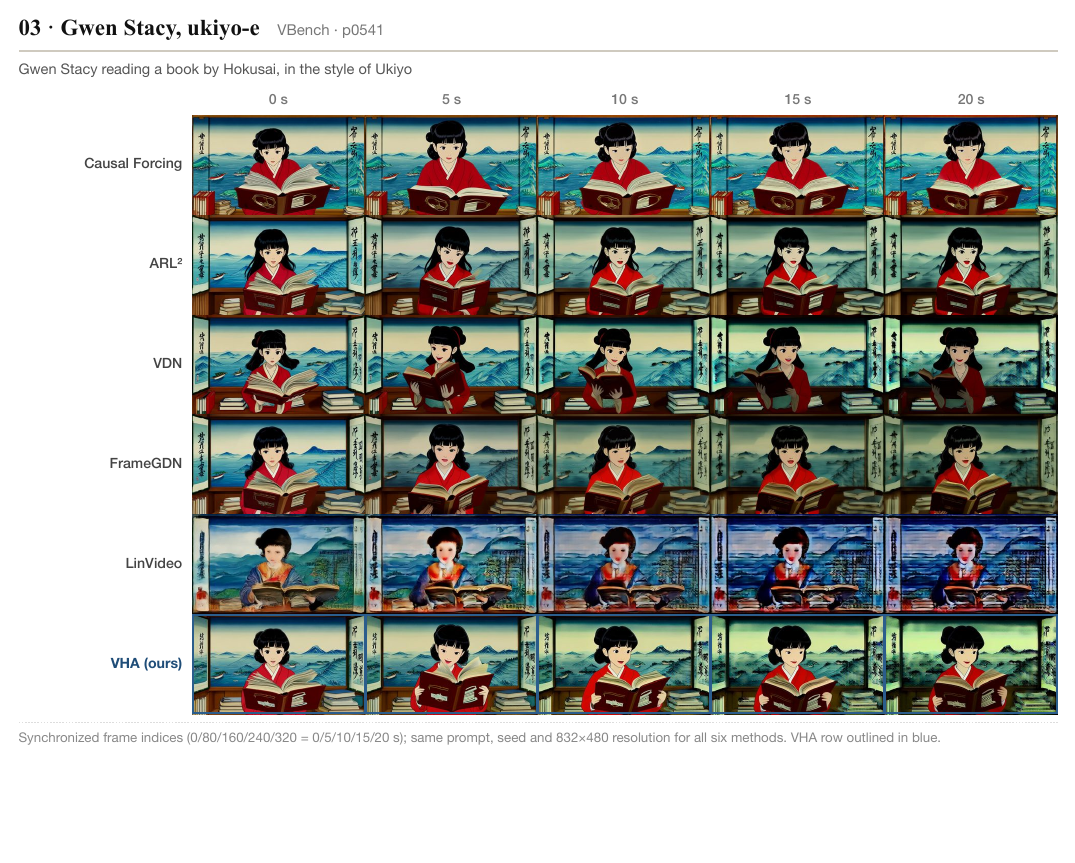}
    \\
    \vspace{-5em}
  \end{minipage}\par\vspace{8pt}
  \begin{minipage}{0.9\textwidth}
    \centering
    \includegraphics[width=\linewidth]{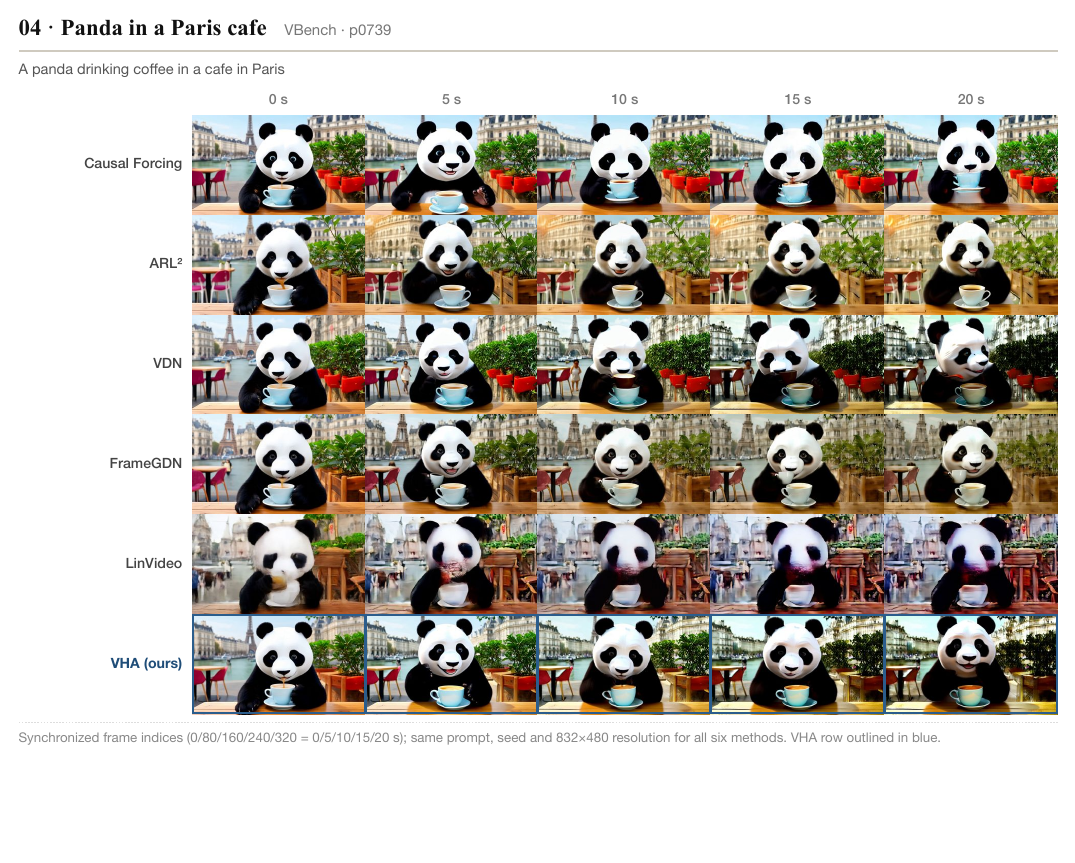}
    \\
    \vspace{-5em}
  \end{minipage}
\end{figure*}

\begin{figure*}[p]
  \centering
  \begin{minipage}{0.9\textwidth}
    \centering
    \includegraphics[width=\linewidth]{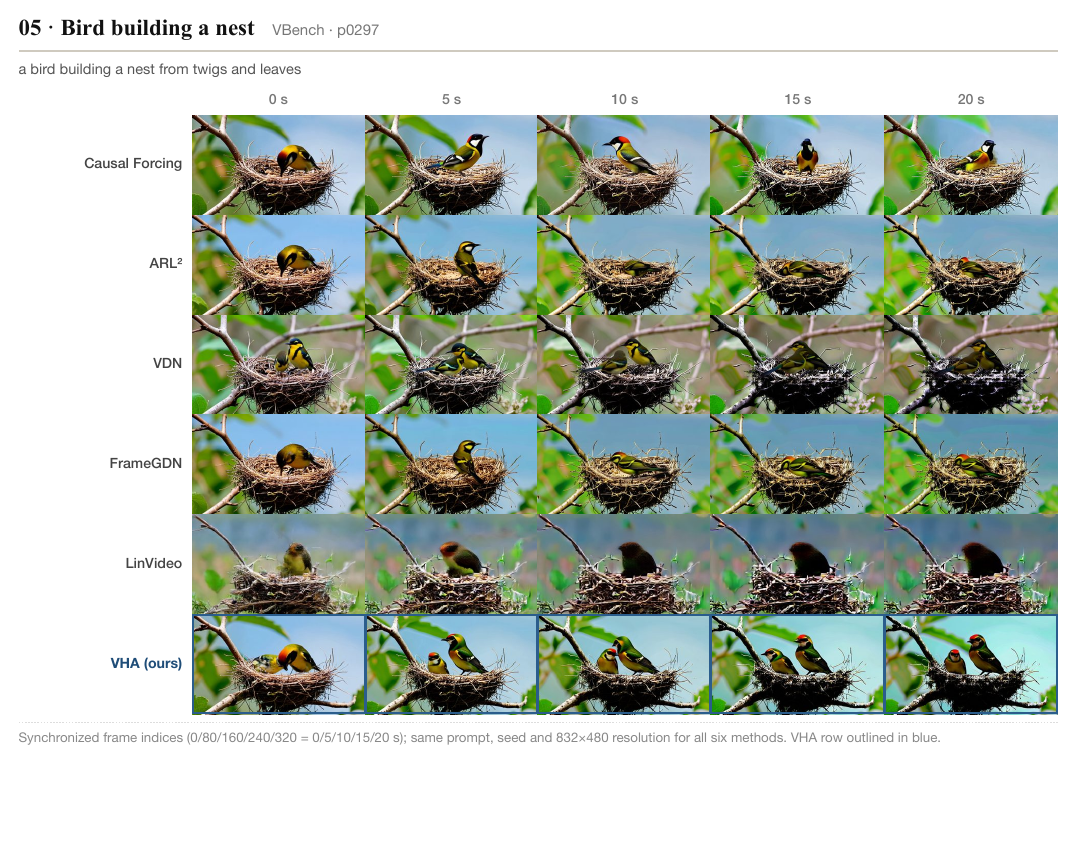}
    \\
    \vspace{-5em}
  \end{minipage}\par\vspace{8pt}
  \begin{minipage}{0.9\textwidth}
    \centering
    \includegraphics[width=\linewidth]{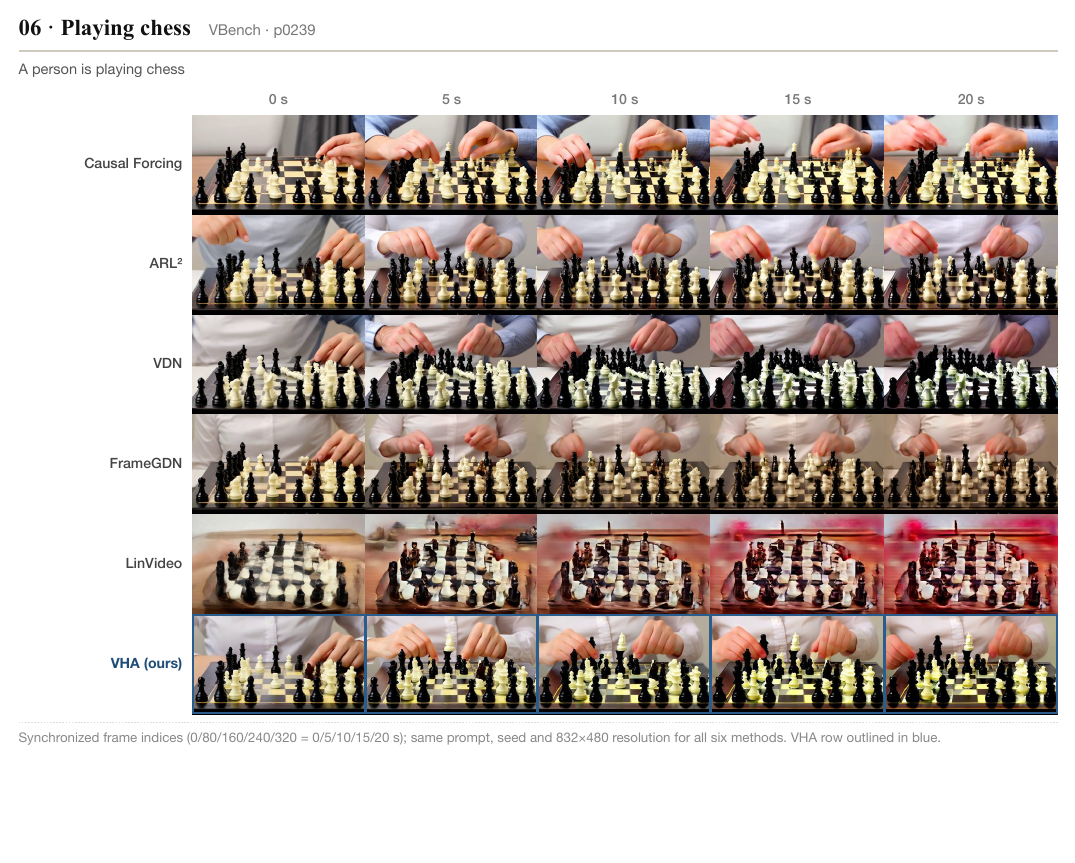}
    \\
    \vspace{-5em}
  \end{minipage}
\end{figure*}

\begin{figure*}[p]
  \centering
  \begin{minipage}{0.9\textwidth}
    \centering
    \includegraphics[width=\linewidth]{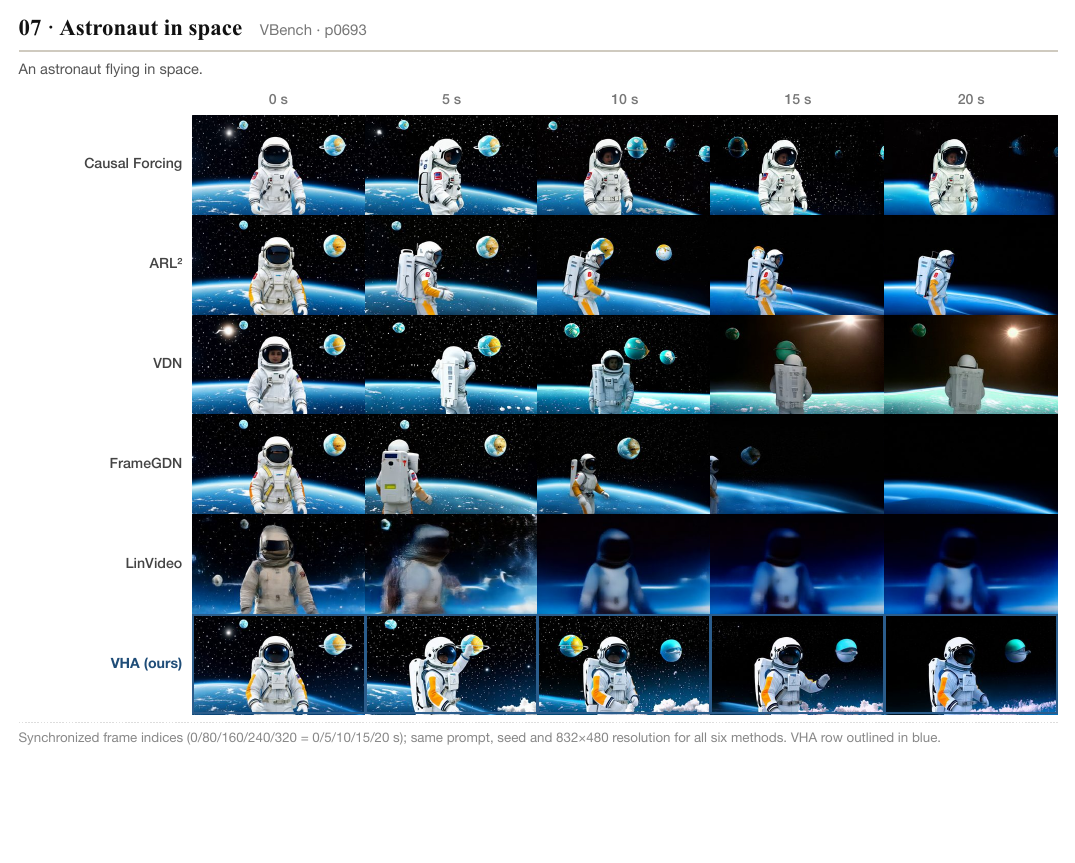}
    \\
    \vspace{-5em}
  \end{minipage}\par\vspace{8pt}
  \begin{minipage}{0.9\textwidth}
    \centering
    \includegraphics[width=\linewidth]{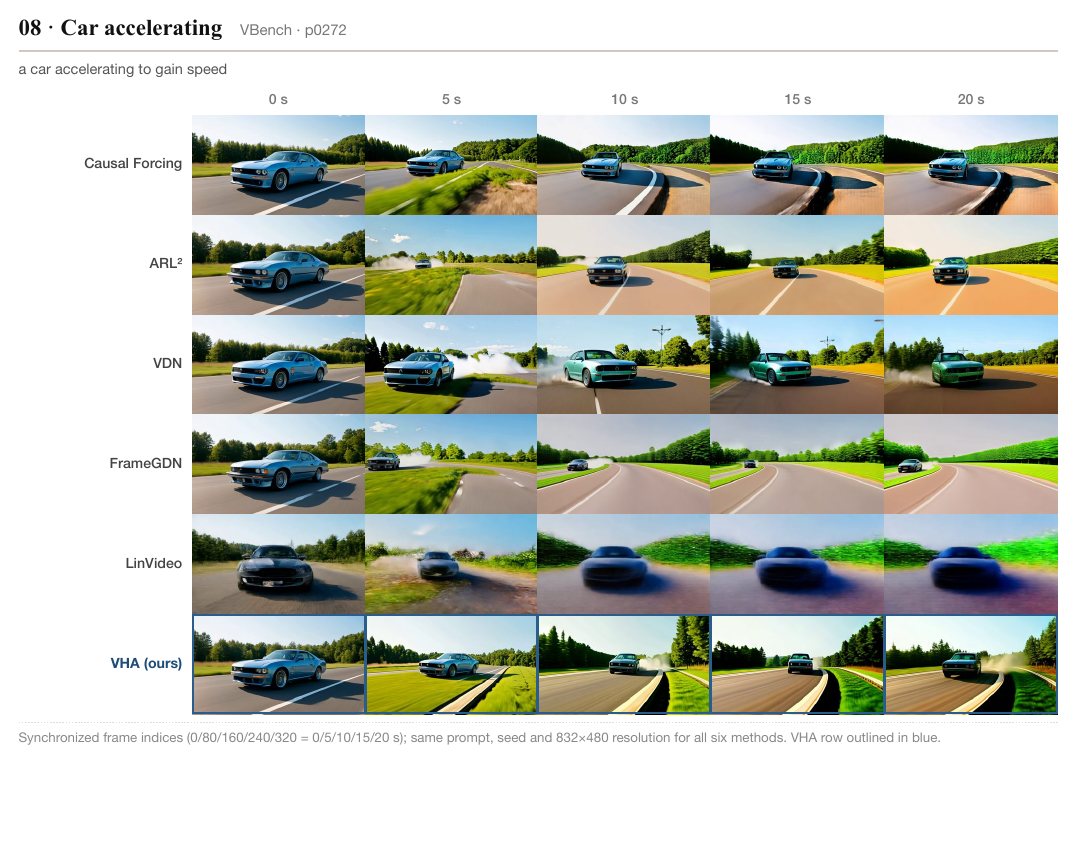}
    \\
    \vspace{-5em}
  \end{minipage}
\end{figure*}

\begin{figure*}[p]
  \centering
  \begin{minipage}{0.9\textwidth}
    \centering
    \includegraphics[width=\linewidth]{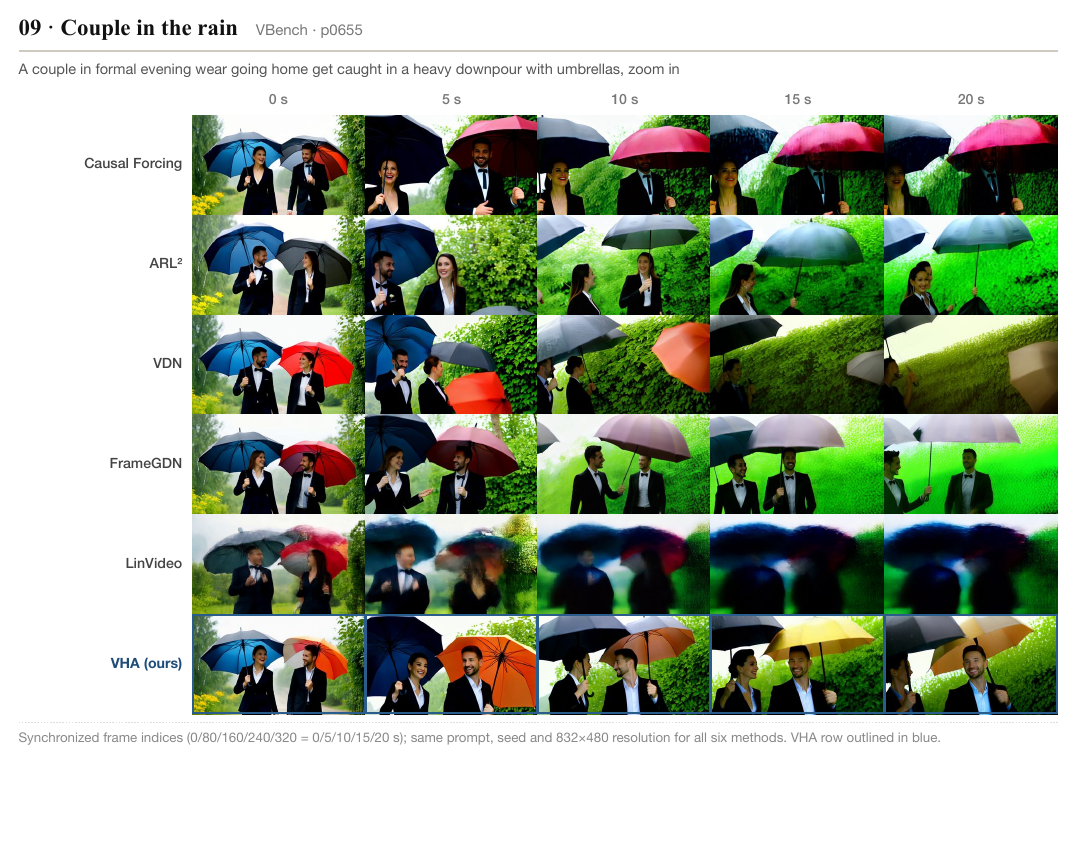}
    \\
    \vspace{-5em}
  \end{minipage}\par\vspace{8pt}
  \begin{minipage}{0.9\textwidth}
    \centering
    \includegraphics[width=\linewidth]{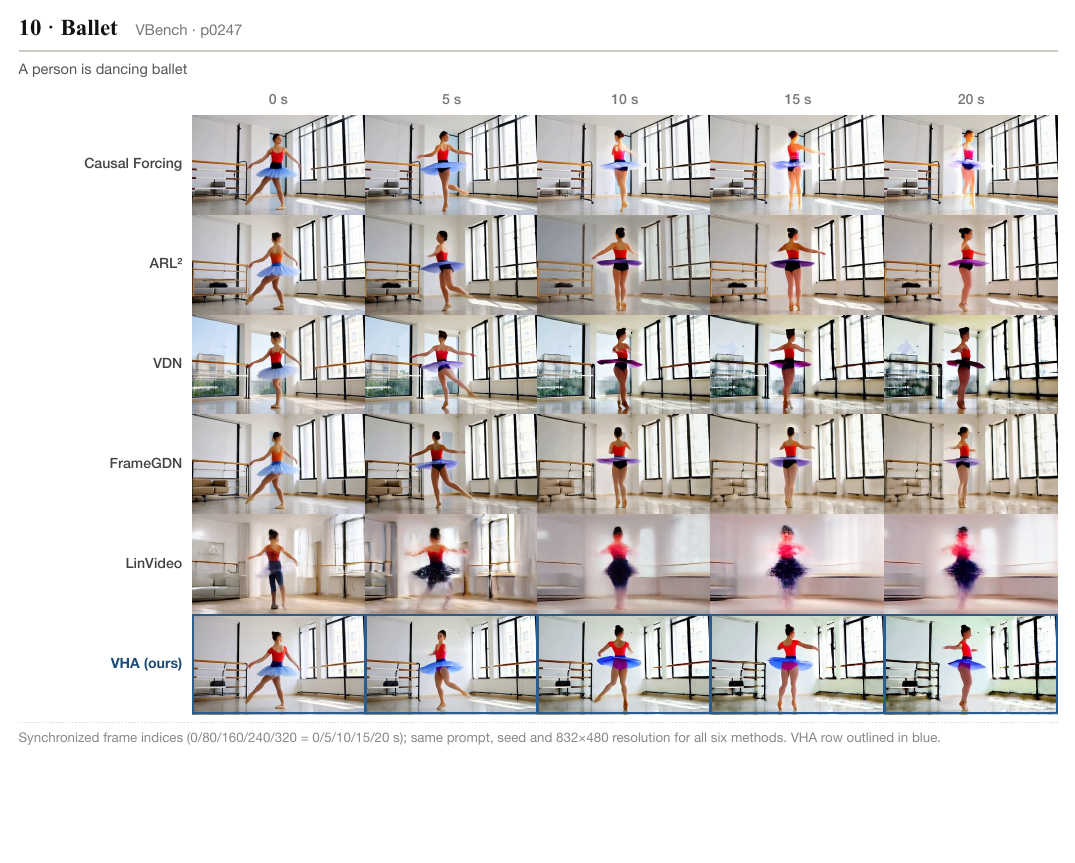}
    \\
    \vspace{-5em}
  \end{minipage}
\end{figure*}

\begin{figure*}[p]
  \centering
  \begin{minipage}{0.9\textwidth}
    \centering
    \includegraphics[width=\linewidth]{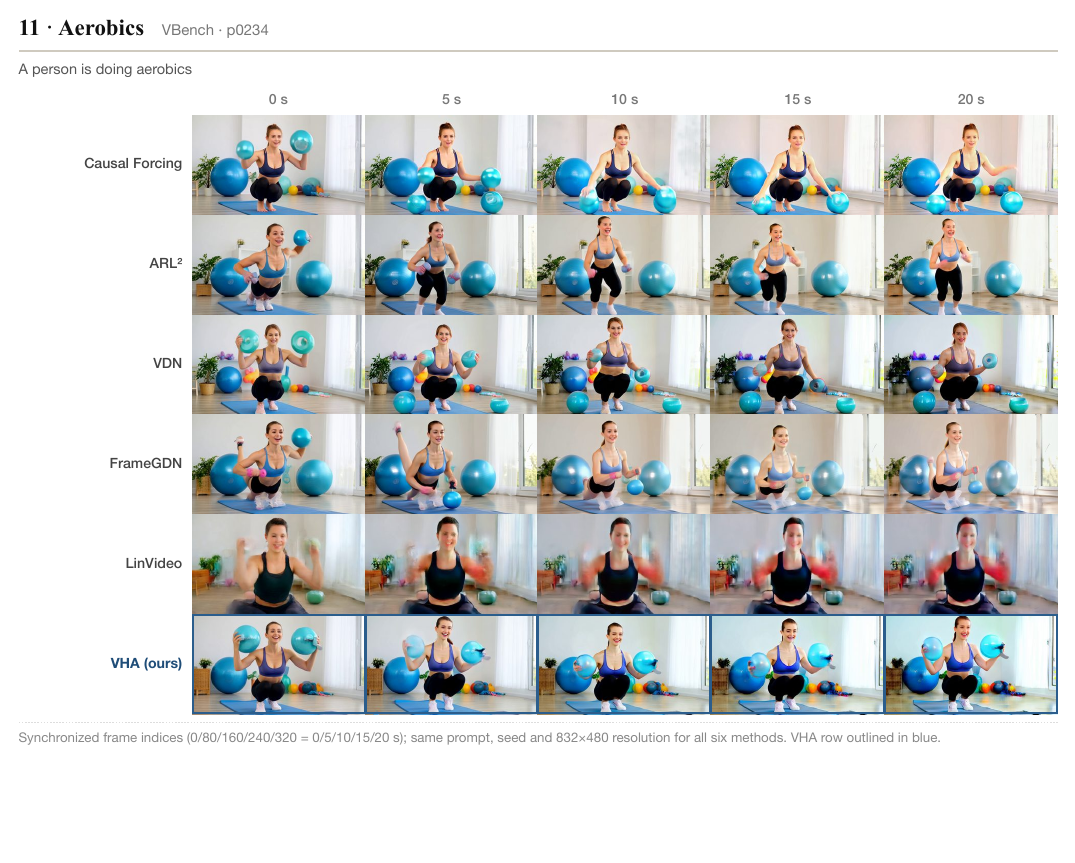}
    \\
    \vspace{-5em}
  \end{minipage}\par\vspace{8pt}
  \begin{minipage}{0.9\textwidth}
    \centering
    \includegraphics[width=\linewidth]{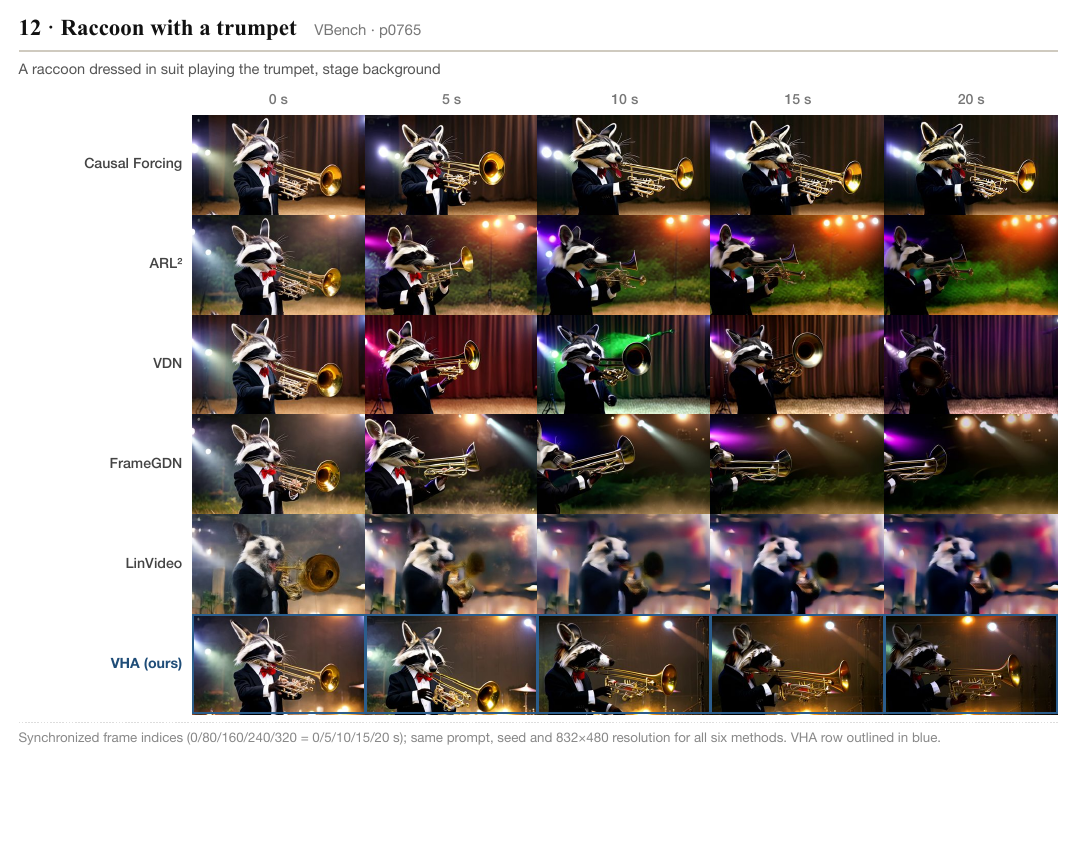}
    \\
    \vspace{-5em}
  \end{minipage}
\end{figure*}

\begin{figure*}[p]
  \centering
  \vspace{-1em}
  \begin{minipage}{0.9\textwidth}
    \centering
    \includegraphics[width=\linewidth]{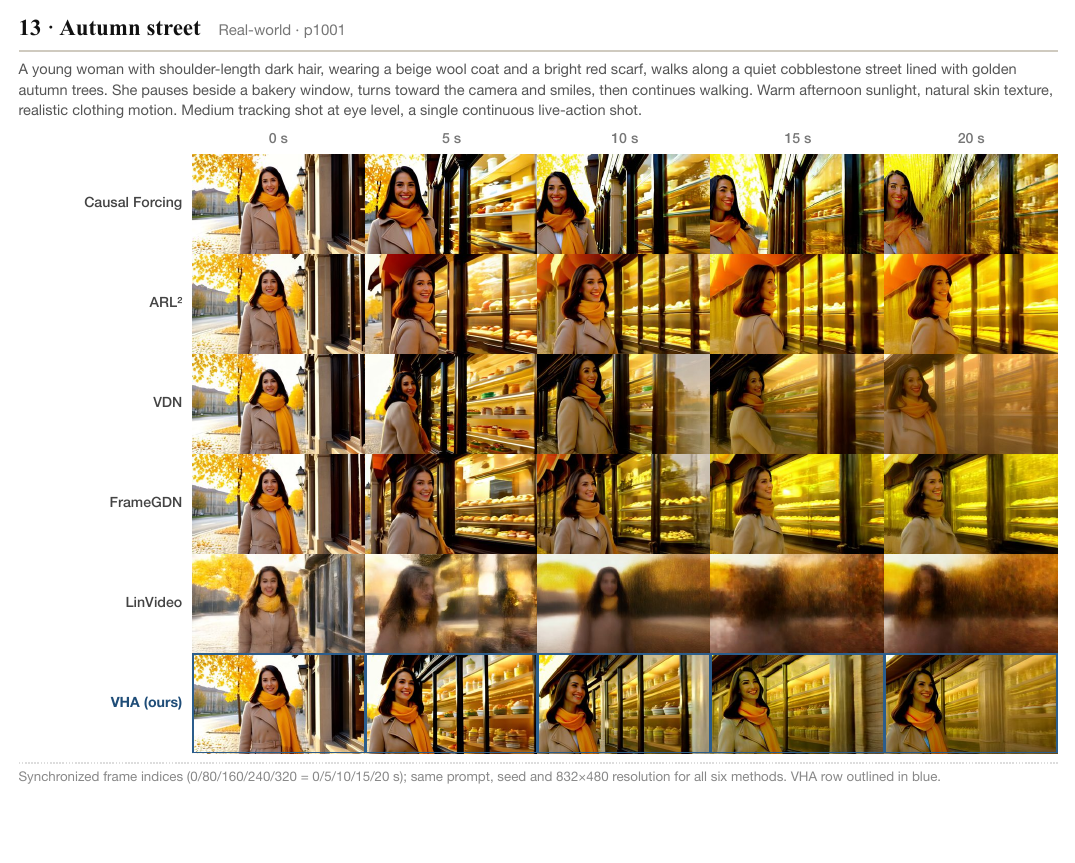}
    \\
    \vspace{-4em}
  \end{minipage}\par\vspace{8pt}
  \begin{minipage}{0.9\textwidth}
    \centering
    \includegraphics[width=\linewidth]{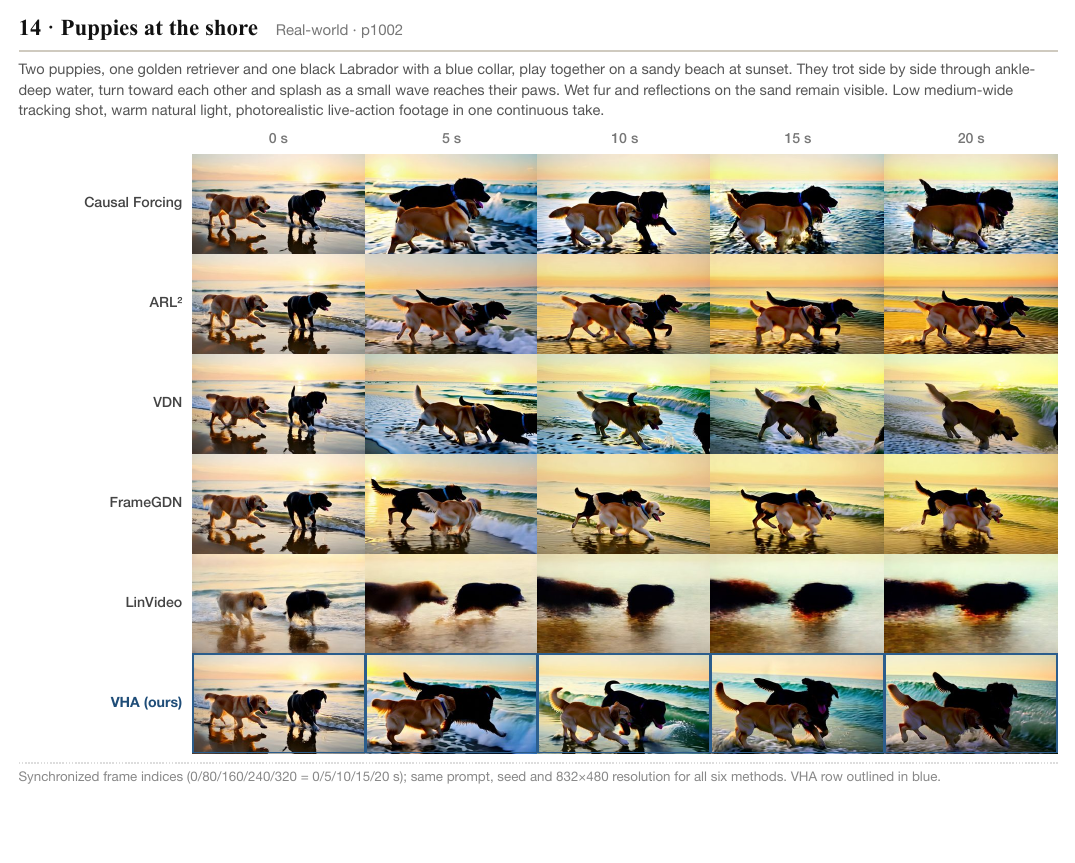}
    \\
    \vspace{-5em}
  \end{minipage}
\end{figure*}

\begin{figure*}[p]
  \centering
  \vspace{-1em}
  \begin{minipage}{0.9\textwidth}
    \centering
    \includegraphics[width=\linewidth]{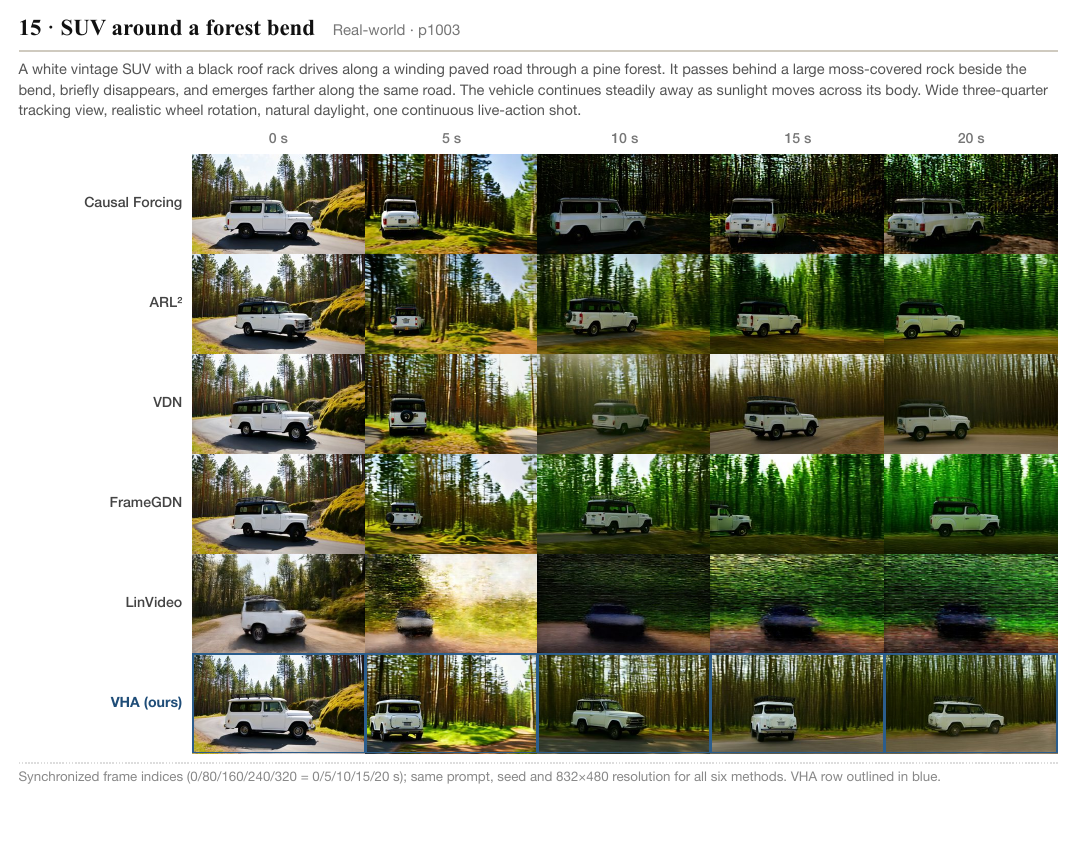}
    \\
    \vspace{-4em}
  \end{minipage}\par\vspace{8pt}
  \begin{minipage}{0.9\textwidth}
    \centering
    \includegraphics[width=\linewidth]{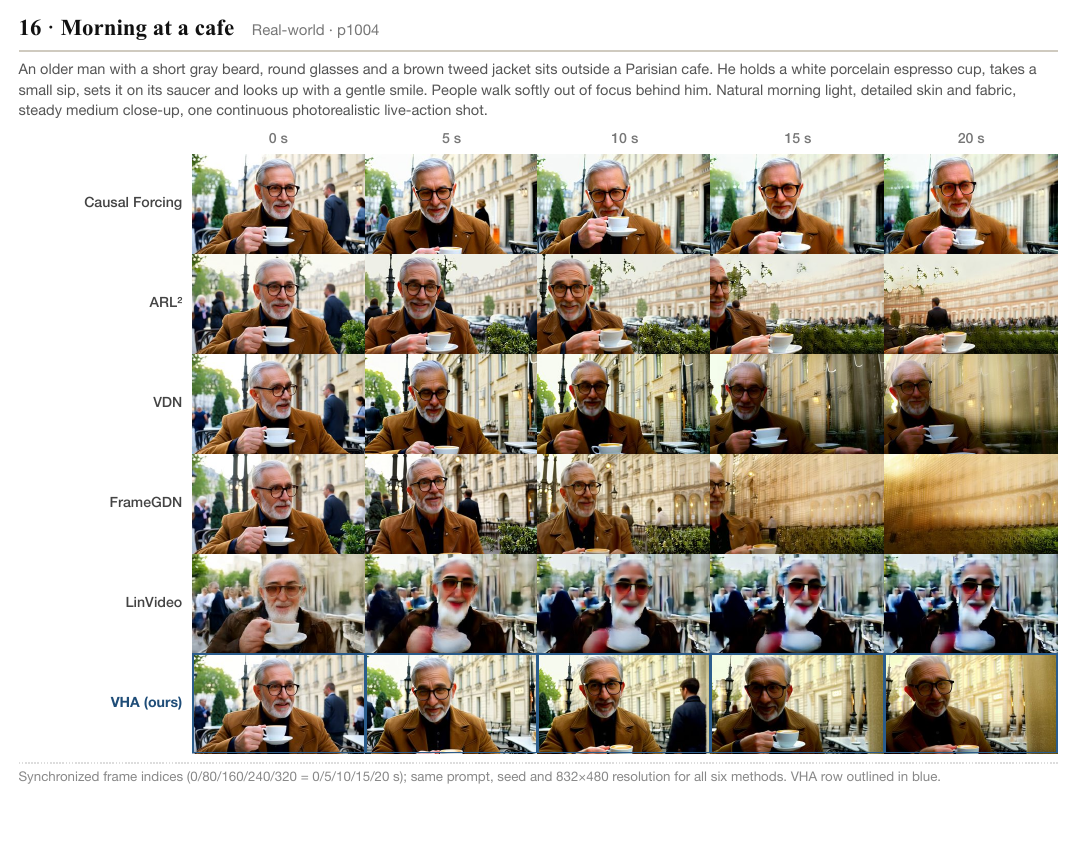}
    \\
    \vspace{-5em}
  \end{minipage}
\end{figure*}

\begin{figure*}[p]
  \centering
  \vspace{-1em}
  \begin{minipage}{0.9\textwidth}
    \centering
    \includegraphics[width=\linewidth]{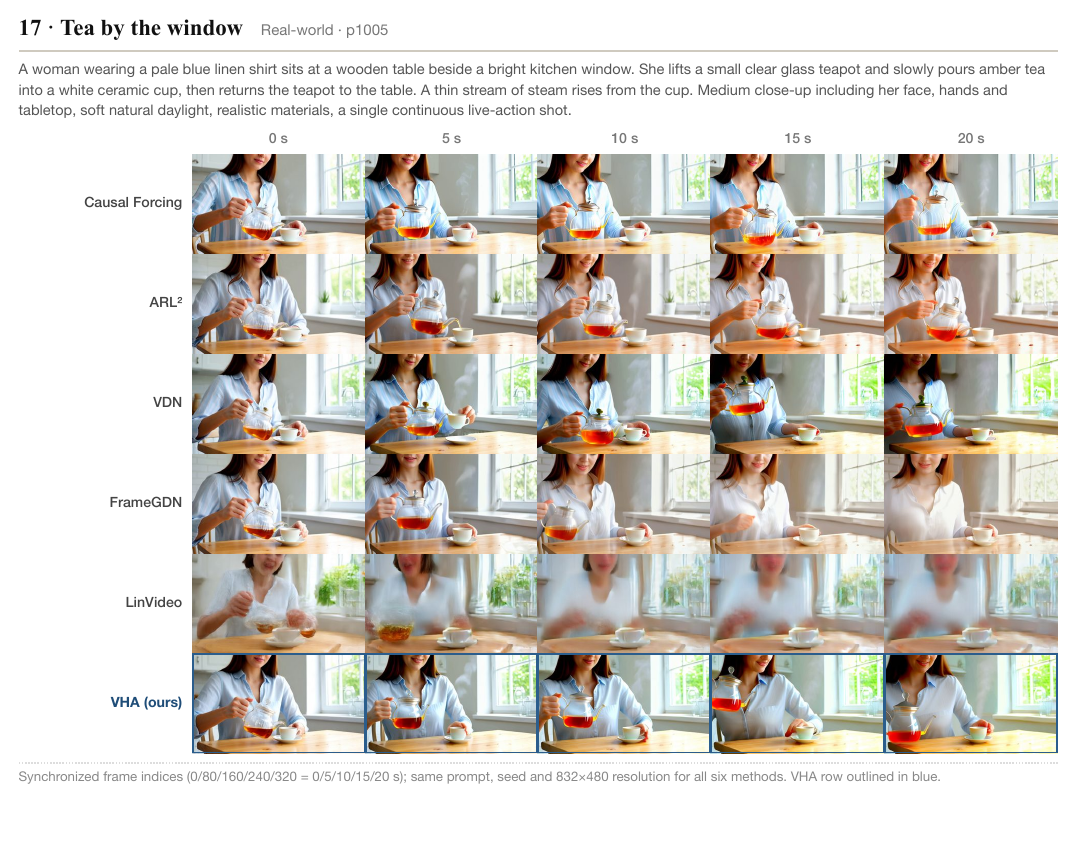}
    \\
    \vspace{-4em}
  \end{minipage}\par\vspace{8pt}
  \begin{minipage}{0.9\textwidth}
    \centering
    \includegraphics[width=\linewidth]{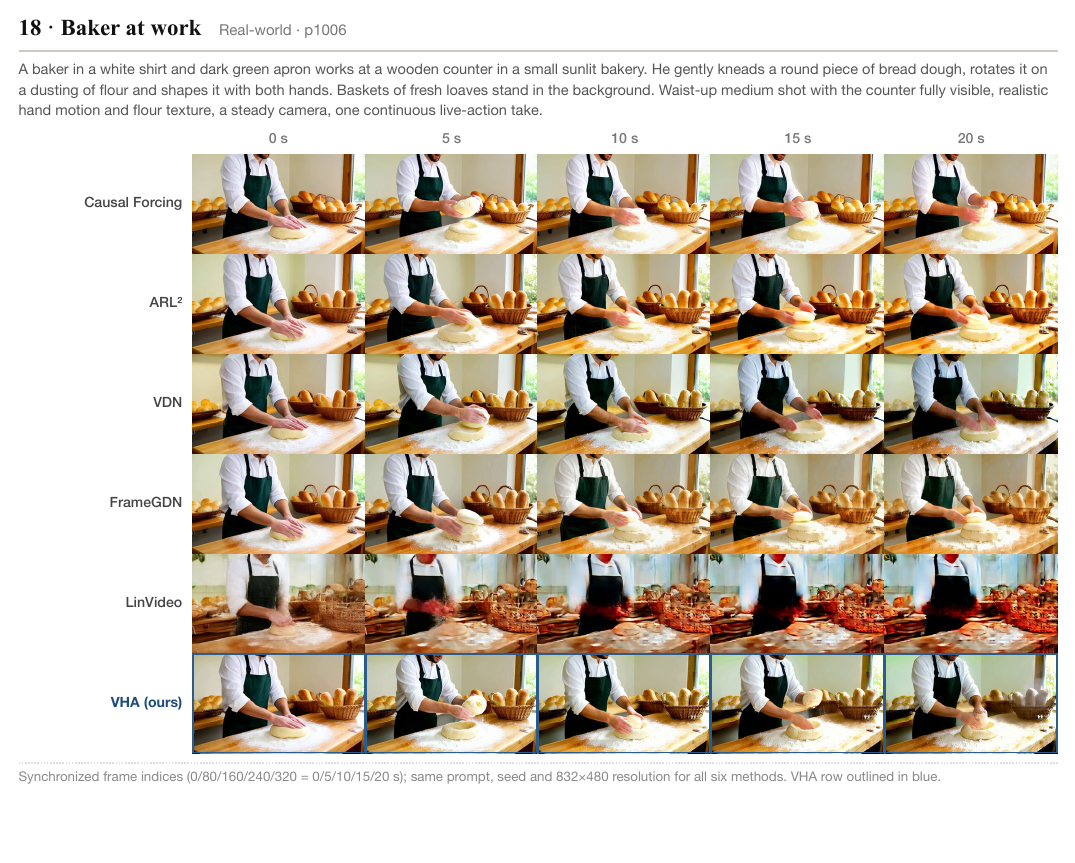}
    \\
    \vspace{-5em}
  \end{minipage}
\end{figure*}

\begin{figure*}[p]
  \centering
  \vspace{-1em}
  \begin{minipage}{0.9\textwidth}
    \centering
    \includegraphics[width=\linewidth]{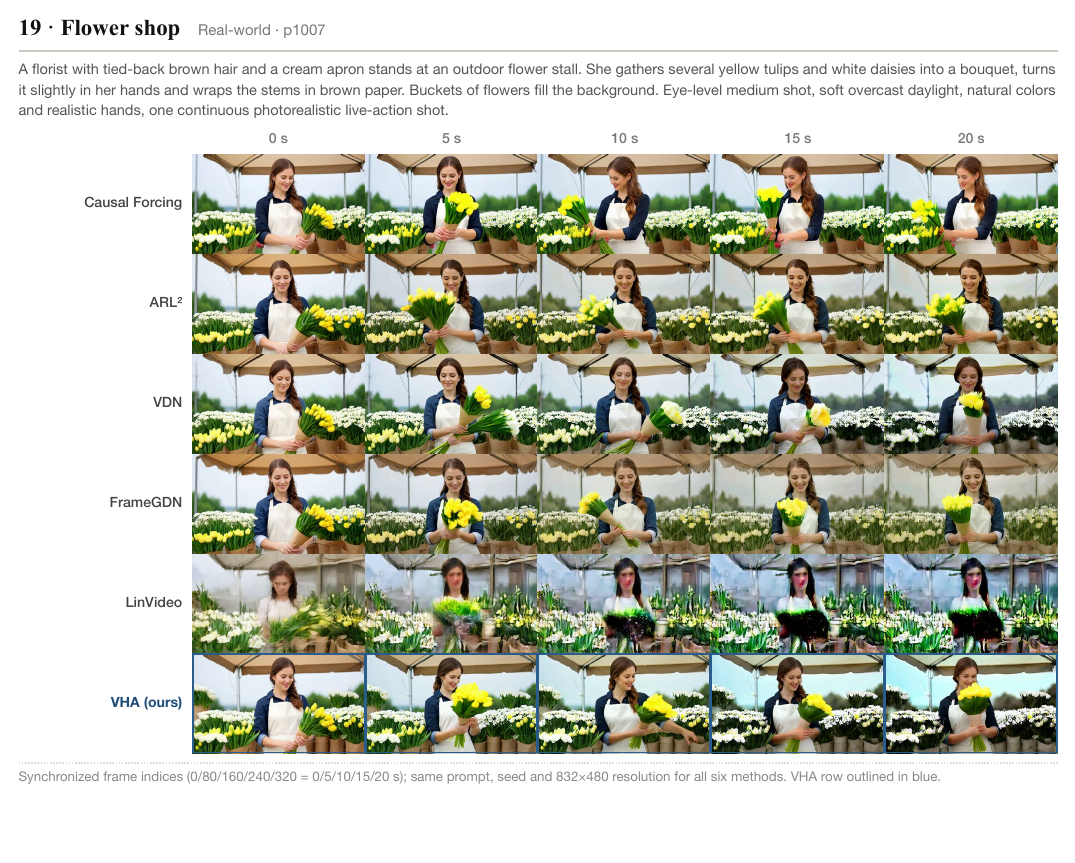}
    \\
    \vspace{-4em}
  \end{minipage}\par\vspace{8pt}
  \begin{minipage}{0.9\textwidth}
    \centering
    \includegraphics[width=\linewidth]{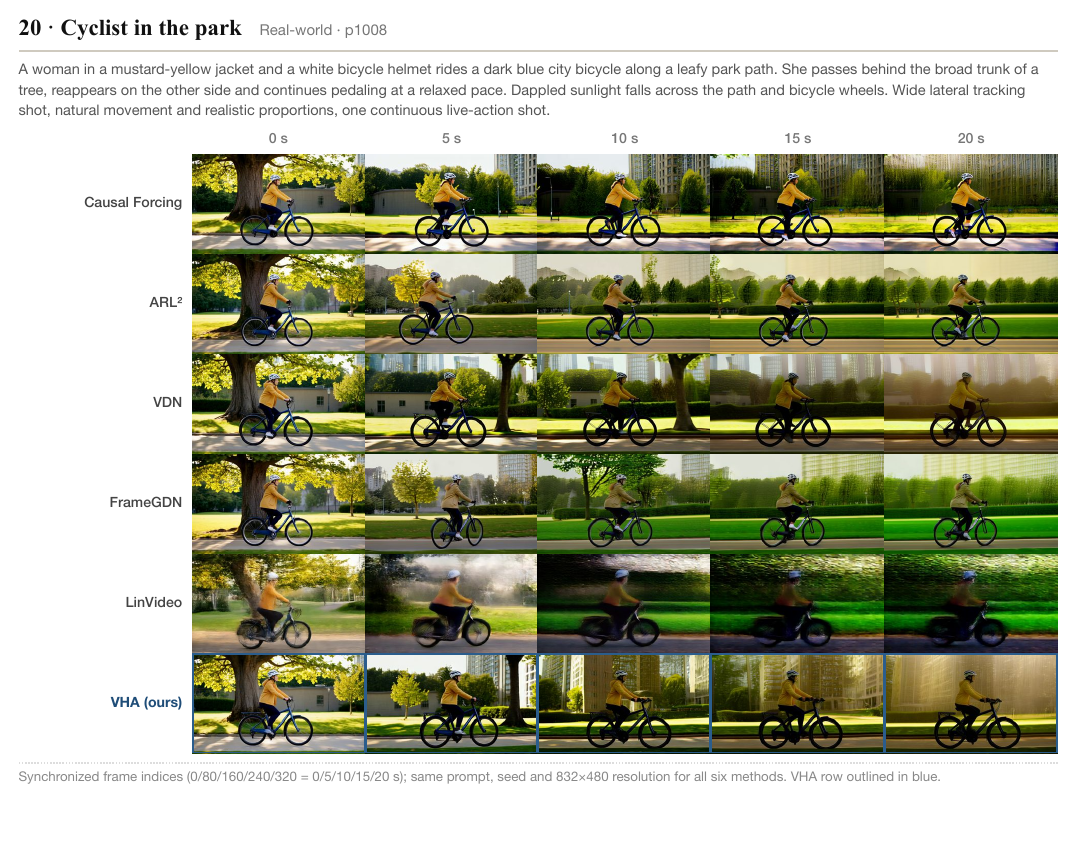}
    \\
    \vspace{-5em}
  \end{minipage}
\end{figure*}

\begin{figure*}[p]
  \centering
  \vspace{-1em}
  \begin{minipage}{0.9\textwidth}
    \centering
    \includegraphics[width=\linewidth]{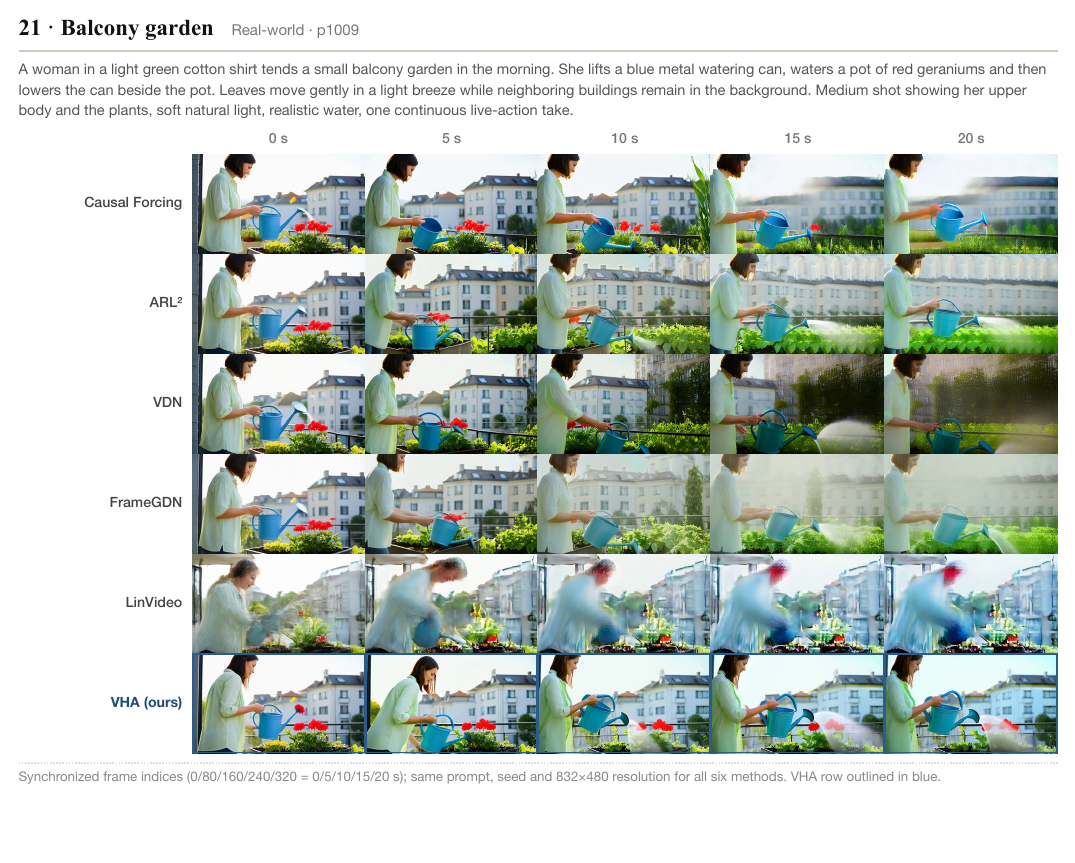}
    \\
    \vspace{-4em}
  \end{minipage}\par\vspace{8pt}
  \begin{minipage}{0.9\textwidth}
    \centering
    \includegraphics[width=\linewidth]{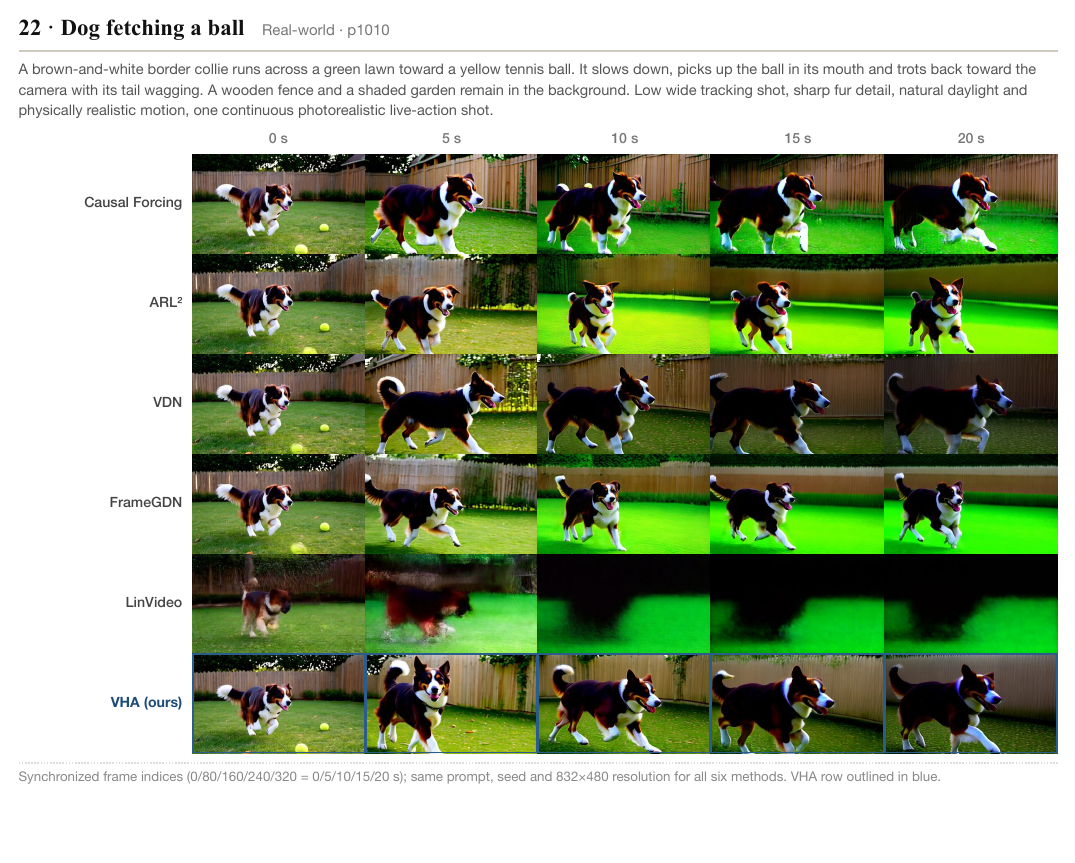}
    \\
    \vspace{-5em}
  \end{minipage}
\end{figure*}

\begin{figure*}[p]
  \centering
  \vspace{-1em}
  \begin{minipage}{0.9\textwidth}
    \centering
    \includegraphics[width=\linewidth]{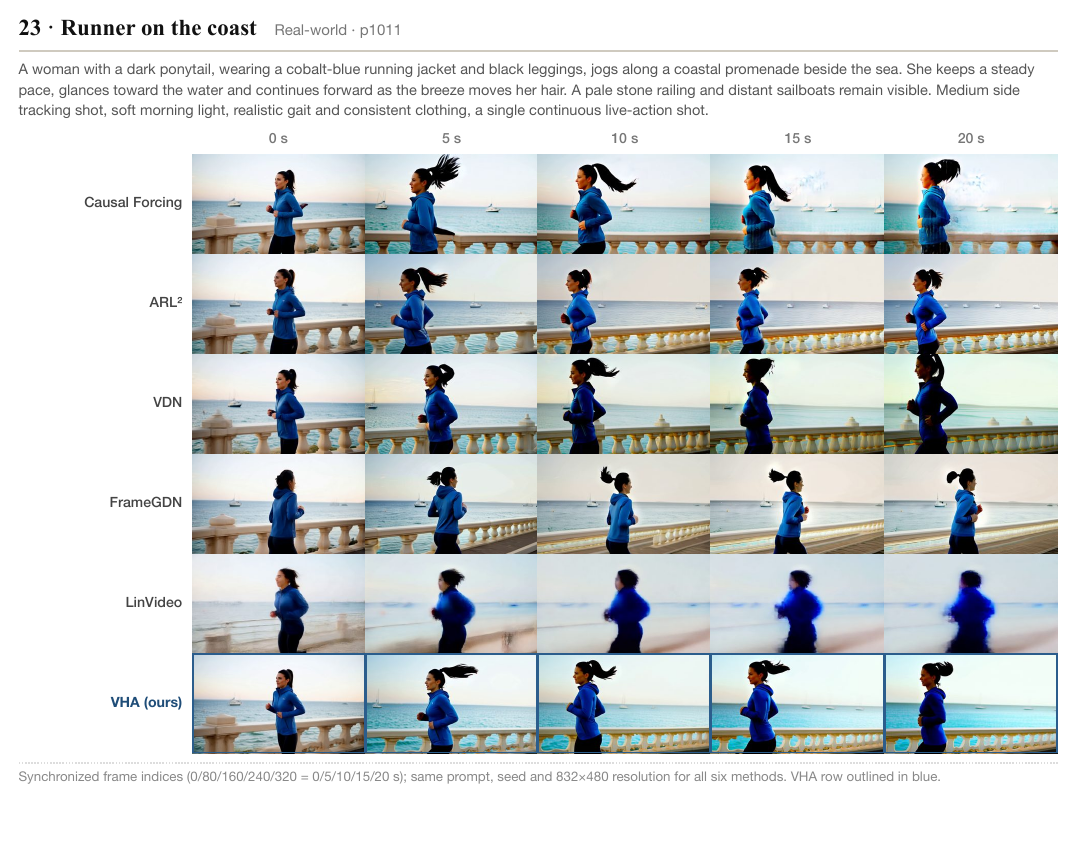}
    \\
    \vspace{-4em}
  \end{minipage}\par\vspace{8pt}
  \begin{minipage}{0.9\textwidth}
    \centering
    \includegraphics[width=\linewidth]{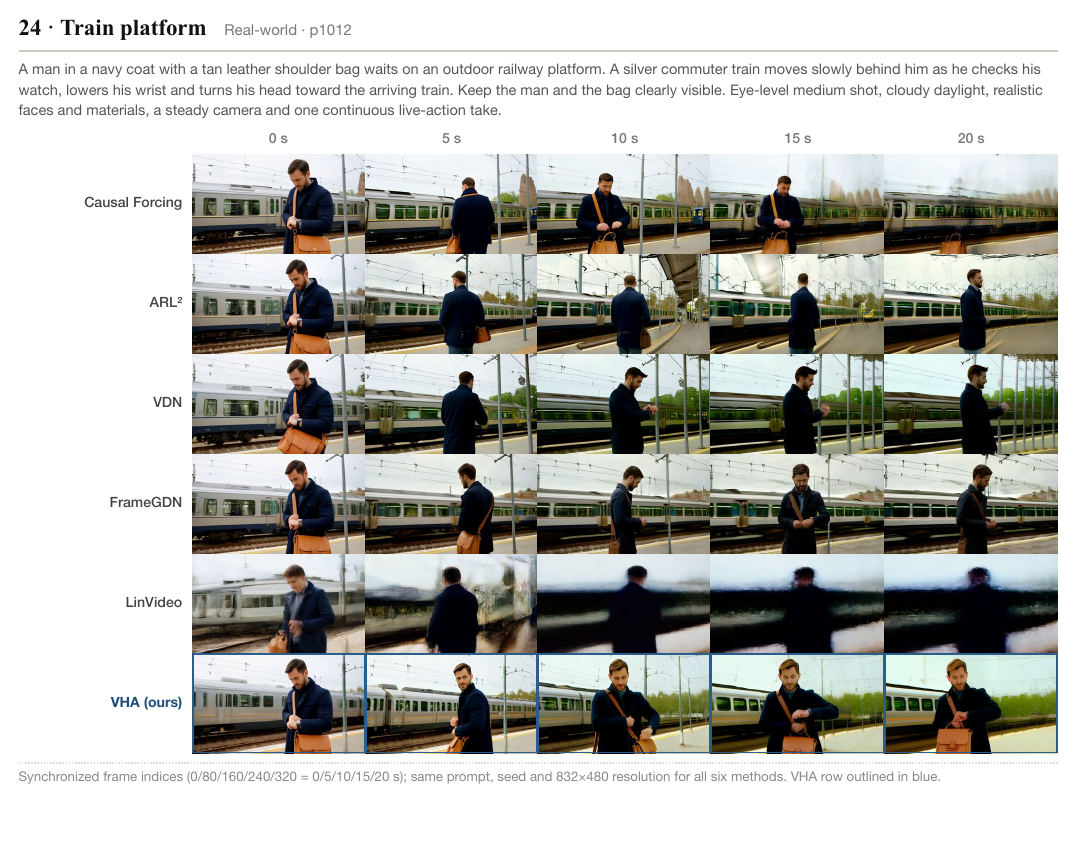}
    \\
    \vspace{-5em}
  \end{minipage}
\end{figure*}


\end{document}